\documentclass[final,3p]{elsarticle}
\usepackage[T1]{fontenc}
\usepackage[utf8]{inputenc}
\usepackage{newtxtext,newtxmath,microtype}
\usepackage{amsmath,mathtools,bm}
\usepackage{graphicx,booktabs,tabularx,array,longtable}
\usepackage{caption,placeins,xcolor,xurl}
\usepackage{hyperref}
\usepackage[nameinlink,noabbrev]{cleveref}
\usepackage{fancyhdr}
\usepackage{enumitem}

\biboptions{sort&compress}
\definecolor{Navy}{HTML}{002D72}
\definecolor{LightBlue}{HTML}{68ACE5}
\definecolor{PalePink}{HTML}{FFD1DC}
\definecolor{BrightPink}{HTML}{FF46A2}
\hypersetup{colorlinks=true,linkcolor=Navy,citecolor=Navy,urlcolor=Navy,
 pdftitle={Separable latent evolution DeepONet for temporal extrapolation and efficient training on fine spatial grids},
 pdfauthor={Tej Sai Kakumanu and Somdatta Goswami},pdfsubject={Manuscript submitted to Computer Methods in Applied Mechanics and Engineering}}
\crefname{figure}{Fig.}{Figs.}\Crefname{figure}{Fig.}{Figs.}
\crefname{table}{Table}{Tables}\Crefname{table}{Table}{Tables}
\crefname{equation}{Eq.}{Eqs.}\Crefname{equation}{Eq.}{Eqs.}
\crefname{section}{Section}{Sections}\Crefname{section}{Section}{Sections}
\crefname{subsection}{Section}{Sections}\Crefname{subsection}{Section}{Sections}
\newcommand{\SLE}{SLED}

\newcommand{\R}{\mathbb{R}}
\newcommand{\loss}{\mathcal{L}}
\newcommand{\mean}{\operatorname{mean}}
\newcommand{\doi}[1]{\href{https://doi.org/#1}{doi:\nolinkurl{#1}}}
\newcolumntype{Y}{>{\raggedright\arraybackslash}X}

\makeatletter
\def\ps@pprintTitle{\let\@oddhead\@empty\let\@evenhead\@empty
 \def\@oddfoot{\hfil\small\thepage\hfil}\let\@evenfoot\@oddfoot}
\makeatother

\begin{document}
\hypersetup{colorlinks=true,linkcolor=Navy,citecolor=Navy,urlcolor=Navy}
\begin{frontmatter}
\title{Separable latent evolution DeepONet for temporal extrapolation and efficient training on fine spatial grids}
\author[umass]{Tej Sai Kakumanu}
\author[jhu_case,jhu_dsai,jhu_apma]{Somdatta Goswami\corref{cor1}}
\ead{somdatta@jhu.edu}
\cortext[cor1]{Corresponding author}
\affiliation[umass]{organization={Department of Mathematics, University of Massachusetts Dartmouth},country={USA}}
\affiliation[jhu_case]{organization={Department of Civil and Systems Engineering, Johns Hopkins University},country={USA}}
\affiliation[jhu_dsai]{organization={Data Science and AI Institute, Johns Hopkins University},country={USA}}
\affiliation[jhu_apma]{organization={Department of Applied Mathematics and Statistics, Johns Hopkins University},country={USA}}

\begin{abstract}
Accurate temporal extrapolation remains a challenge for neural operators applied to time-dependent partial differential equations (PDEs). Conventional deep operator networks (DeepONets) with a space--time trunk encounter time inputs outside the training interval, while autoregressive formulations accumulate errors over successive predictions. Time-integrated neural operators that advance the physical field require network evaluations over the entire spatial grid at each integration stage. We introduce the separable latent evolution DeepONet (\SLE), which learns the temporal tangent of a low-dimensional latent state. An encoder maps the initial field to the latent state, which is then advanced using a classical numerical integrator. A DeepONet decoder reconstructs the physical field using the evolving latent state as the branch input and the spatial coordinates as the trunk inputs. In two and three dimensions, we employ a separate trunk network for each spatial coordinate. The resulting spatial basis is evaluated once and reused at all output times. \SLE{} supports data-driven, physics-informed, and hybrid training. For physics-informed training, we obtain the temporal derivative of the predicted field through a Jacobian--vector product of the decoder with the latent tangent. We evaluate \SLE{} against a conventional DeepONet (Vanilla) on five PDEs ranging from 1D Burgers to 3D heat. Within the training interval, the errors of the two architectures are of the same order; beyond it, \SLE{} reduces the mean endpoint relative $L^2$ error by 59.2--95.7\% in data-driven training and 61.8--88.5\% in physics-informed or hybrid training. On the two one-dimensional problems, \SLE{} is also more accurate in physics-informed and hybrid training, whereas TI-DeepONet attains a lower whole-trajectory error in data-driven training. In physics-informed training, \SLE{} achieves up to a 2.4-fold speedup per training update and reduces peak GPU memory consumption by up to 92.6\%. In data-driven training, the computational advantage becomes more pronounced as spatial resolution increases. Finally, we extend \SLE{} to 3D phase-field fracture by replacing time with the prescribed displacement. On the training grid, \SLE{} reduces the time per update and the peak GPU memory by 53.1\% and 98.4\%, respectively.
\end{abstract}
\begin{keyword}
DeepONet \sep Latent time integrator \sep Separable trunk networks \sep Temporal extrapolation \sep Physics-informed learning \sep Phase-field fracture
\end{keyword}
\end{frontmatter}
\section{Introduction}\label{sec:introduction}

High-fidelity numerical approaches, such as finite element and finite difference methods, are widely used to simulate and predict the behavior of physical systems. However, their cost becomes prohibitive in many-query settings, such as design optimization, uncertainty quantification, and inverse problems, in which the governing equations must be solved repeatedly for different inputs. For time-dependent problems, each solution may also require integration over long time horizons on fine spatial discretizations. These requirements have motivated the development of surrogate models, such as neural operators, that approximate the solution operator over a family of inputs. Neural operators learn the solution operator of a partial differential equation (PDE), \textit{i.e.}, the mapping from an input function, such as an initial condition, a coefficient field, or a source term, to the corresponding solution field~\citep{kovachki2023operator}. Once trained, a neural operator predicts the solution for a new input without solving the PDE again. These neural surrogates can be trained with labeled input--solution pairs from numerical simulations and/or experiments, with the residual of the governing equations, or with both~\citep{lu2021deeponet,wang2021physics}. Two widely used architectures are the deep operator network (DeepONet)~\citep{lu2021deeponet} and the Fourier neural operator (FNO)~\citep{li2021fno}. In this work, we build on DeepONet, which represents the solution as a sum of basis functions of the query coordinates, weighted by coefficients that depend on the input function. This separation allows the variables on which the coefficients and the basis functions depend to be chosen independently, which we exploit in this work.  

Neural operators are applied to time-dependent problems in one of two ways. In a full rollout, the operator maps the input function and a query time directly to the solution at that time. Such a model predicts the solution at any time without stepping, but beyond the training interval its trunk is evaluated at times absent from the training data, where its output is not constrained~\citep{zhu2023reliable}. An autoregressive operator instead learns the map from the current state to the state after a short time window and applies it repeatedly~\citep{wang2023longtime}. This approach respects temporal causality and resembles a classical time-stepping scheme, but the errors of successive steps accumulate, and the prediction can lose accuracy and stability over long horizons~\citep{lippe2023pderefiner}. The time-integrated DeepONet (TI-DeepONet) reduces this accumulation by learning the time derivative of the field, referred to as the temporal tangent, and advancing the field with a classical integrator~\citep{nayak2026ti}, and PITI-DeepONet learns the temporal tangent with physics-informed losses~\citep{mandl2026piti}; error-controlled numerical correction has also been proposed to stabilize autoregressive rollouts~\citep{roy2026anchor}. Since these methods advance the physical field, the operator is evaluated on the full spatial grid at every stage of every integration step. Hence, training these models on fine two- and three-dimensional grids can be computationally expensive and, in some cases, intractable~\citep{kontolati2024latent}.

Two lines of work have been proposed to mitigate the computational challenges of learning the solution on the full spatial grid. The first learns a low-dimensional representation of the solution and evolves this representation in time. Autoencoder-based reduced-order models learn such a representation from data~\citep{lee2020model,fresca2022pod,fries2022lasdi}. Latent DeepONet (L-DeepONet) learns the solution operator in the latent space of a pre-trained autoencoder~\citep{kontolati2024latent}, and PI-Latent-NO extends this idea to physics-informed training~\citep{karumuri2026pilatent}. In both models, time is an input of the network, so the latent state at a given time is not computed from the state at an earlier time, and the limitation of a full rollout beyond the training interval remains. Latent neural ordinary differential equations (ODEs)~\citep{chen2018node} address this by learning the time derivative of the latent state, and they have been combined with convolutional and coordinate-based decoders~\citep{regazzoni2024ldnet,longhi2026latent,yin2023dino,serrano2023coral,li2026nodeonet} and with physics-informed losses~\citep{kim2024cnfrom,wang2025pido}. Several of these models obtain the latent state of a new input by auto-decoding, that is, by optimizing it until the decoder reproduces the input, which adds an optimization problem at inference~\citep{yin2023dino,serrano2023coral}. The second line of work reduces the number of network evaluations needed to cover the space--time domain. In separable networks, each coordinate is processed by its own network, so that on a tensor grid with $N_j$ points along axis $j$ the networks are evaluated at $\sum_j N_j$ axis positions rather than at $\prod_j N_j$ points~\citep{cho2023spinn}, and separable PI-DeepONet, SepONet, and SPINONet apply this factorization to the trunk network of DeepONet~\citep{mandl2025separable,yu2024seponet,garg2026spinonet}. In these models, however, time is one of the factorized coordinates, so the trunk is still evaluated at unseen times during extrapolation. Other operators separate time from space: PI-SWNO computes the coefficients of time-independent spatial bases with a network that takes time as an input~\citep{ding2026piswno}, a tensor-decomposition operator advances the coefficients of its spatial basis with linear dynamics obtained by dynamic mode decomposition~\citep{chen2025tensor}, and TrTINO combines a time-delay encoding of the inputs with a spatial basis obtained by proper orthogonal decomposition on the training grid~\citep{zhou2026tino}. None of these three models learns a nonlinear evolution of a state that can be continued by time integration beyond the training interval.

Each of these approaches addresses only part of the problem. Time-integrated DeepONets advance the solution causally with a classical integrator, but the state they integrate is the full field. L-DeepONet and PI-Latent-NO reduce the size of the state but keep time as a network input. Latent ODE models integrate a low-dimensional state, but in most of them the decoder takes the latent state and the spatial coordinate jointly as input~\citep{regazzoni2024ldnet,yin2023dino,serrano2023coral,kim2024cnfrom}, so the decoder network is evaluated at every query point for every output time, and the cost of reconstructing the field on fine grids remains. Separable networks reduce the cost of evaluating the spatial network, but they treat time as one of the factorized coordinates. In this work, we propose the separable latent evolution DeepONet (\SLE), which is designed to reduce both the cost of the time integration and the cost of the field reconstruction while keeping the time integration that enables prediction beyond the training interval. An encoder maps the initial condition to a low-dimensional latent state, a tangent network defines the time derivative of this state, and a classical integrator advances it in time. The cost of each integration step is therefore independent of the spatial resolution, and predictions beyond the training interval are obtained by continuing the integration. The field is reconstructed by a DeepONet decoder in which the latent state determines the branch coefficients and the trunk depends only on the spatial coordinates. The trunk is therefore never evaluated at unseen times, its basis functions are computed once per query grid and reused at every output time, and in two and three dimensions it is factorized along the coordinate axes, so that on a tensor grid its networks are evaluated only at the distinct values of each coordinate. The encoder is a feed-forward network, and the latent state of a new input is obtained without solving an optimization problem. For physics-informed training, the time derivative of the prediction follows from the chain rule through the latent state and is computed with forward-mode automatic differentiation, so that the same architecture can be trained with data, with the governing equations, or with both. Among the latent ODE models above, NODE-ONet also reconstructs the field from a time-independent spatial basis, but it initializes the latent state with a linear projection of the discretized input~\citep{li2026nodeonet}, and its basis is not factorized along the coordinate axes. The main contributions of this work are as follows:
\begin{itemize}[nosep, leftmargin=*]
    \item We propose \SLE, in which a low-dimensional latent state is advanced with a learned temporal tangent and a classical integrator, and the field is reconstructed by a DeepONet decoder whose spatial trunk does not depend on time and is factorized along the coordinate axes. The same architecture is trained with data, with the governing equations, or with both.
    \item We evaluate \SLE{} on five PDEs in one to three spatial dimensions, with data-driven and physics-informed or hybrid training. In all ten settings, \SLE{} reduces the final-time error relative to a DeepONet with a space--time trunk. On the two one-dimensional problems, it is also more accurate than a latent DeepONet in both training regimes and than PITI-DeepONet in physics-informed training, whereas TI-DeepONet attains a lower whole-trajectory error in data-driven training.
    \item We show that, on the grids used for physics-informed and hybrid training, one training update (one optimizer step) of \SLE{} is 1.4 to 2.4 times faster and requires 5.5 to 13.6 times less peak GPU memory than that of a DeepONet with a space--time trunk, and that in data-driven training the runtime advantage mostly appears on grids finer than the stored data.
    \item We extend \SLE{} to three-dimensional phase-field fracture in a heterogeneous composite, with the monotonically increasing imposed displacement in place of time.
\end{itemize}

The remainder of the paper is organized as follows. \Cref{sec:method} describes the baseline and the formulation of \SLE. \Cref{sec:results} presents the numerical experiments, and \cref{sec:ablations} reports the ablation studies. \Cref{sec:discussion} discusses the results and concludes the paper, and \cref{sec:limitations} outlines the limitations and directions for future work.

\section{Methodology}\label{sec:method}

\noindent We consider a field $u(t,\bm{x};a)$ defined on a spatial domain $\Omega\subset\R^d$, with $d\in\{1,2,3\}$, and a time interval $[0,T]$, where $T$ is the final time. The field satisfies a time-dependent PDE of the form
\begin{equation}
 \partial_t u+\mathcal N[u;t]=0,\qquad u(0,\bm{x})=a(\bm{x}),
 \qquad \mathcal B[u]=0\quad\text{on }\partial\Omega,
 \label{eq:problem}
\end{equation}
where $\mathcal N$ is a spatial differential operator, which may be nonlinear and may depend on time through a forcing term, $\mathcal B$ is the boundary operator, and $a(\bm{x})$ is the initial condition. The solution operator $\mathcal G:a\mapsto u$ maps the initial condition to the solution $u(t,\bm{x})$ on $[0,T]\times\Omega$. The initial condition is observed at a fixed set of sensor locations $\mathcal S$, and we denote these values by $a|_{\mathcal S}$.

\subsection{Vanilla DeepONet}\label{sec:vanilla}
The baseline in this study is the original DeepONet~\citep{lu2021deeponet}, which consists of a branch network and a trunk network. The branch network maps the initial condition sampled at the sensor locations to the coefficients $\beta_k$, and the trunk network maps a space--time query coordinate $(t,\bm{x})$ to the basis functions $\tau_k$. The prediction is the sum of the element-wise (Hadamard) product of the two outputs,
\begin{equation}
 \widehat u(t,\bm{x};a)=\sum_{k=1}^{p}\beta_k(a|_{\mathcal S})\,\tau_k(t,\bm{x}),
 \label{eq:vanilla}
\end{equation}
where $p$ is the number of basis functions. We refer to this model as Vanilla. In physics-informed training, the derivatives in the residual, such as $\partial_t\widehat u$, $\nabla\widehat u$, and $\Delta\widehat u$, are obtained by automatic differentiation of $\widehat u$ with respect to the trunk inputs~\citep{wang2021physics}; as for \SLE{}, we use forward mode.

The cost of training Vanilla is dominated by the evaluations of the trunk network and, in physics-informed training, by the computation of the derivatives. Consider one training update, \textit{i.e.}, one optimizer step, with a batch of $n_s$ initial conditions, $K$ output times, and a spatial tensor grid with $N_j$ points along axis $j$, so that the grid contains $P=\prod_{j=1}^{d}N_j$ points. The branch is evaluated $n_s$ times, whereas the trunk is evaluated at all $KP$ space--time points, and the prediction is an array of size $n_s\times K\times P$. On a three-dimensional grid with $N_j=128$ and $K=16$ output times, the trunk is therefore evaluated at about $3.4\times10^{7}$ points in every update. In physics-informed training, the first derivatives of the prediction with respect to $(t,\bm{x})$ form an array of size $n_s\times K\times P\times(d+1)$, and each second derivative in the residual adds an array of size $n_s\times K\times P$. The trunk activations at all $KP$ points must also be stored for backpropagation, so both the runtime and the memory of an update grow in proportion to $KP$. In our experiments, the physics-informed Vanilla updates exceed the 80~GB memory of an A100 GPU at a $648\times648$ grid for both two-dimensional problems (\ref{app:cost}).

\subsection{Separable latent evolution DeepONet}\label{sec:sled}
The separable latent evolution DeepONet (\SLE{}) consists of three networks that are trained together: an encoder $E_\eta$, a tangent network $F_\phi$, and a DeepONet decoder $D_\theta$. The encoder maps the initial condition sampled at the sensor locations to a latent state $z_0\in\R^{d_z}$, whose dimension $d_z$ is much smaller than the number of sensor values. The tangent network defines the time derivative of the latent state, and a classical integrator advances the latent state in time. The decoder reconstructs the field from the latent state at any spatial query point. The model is written as
\begin{equation}
 z_0=E_\eta(a|_{\mathcal S}),\qquad
 \frac{\mathrm dz}{\mathrm dt}=F_\phi(z,t),\qquad
 \widehat u(t,\bm{x};a)=D_\theta(z(t),\bm{x}),
 \label{eq:latent}
\end{equation}
where $z(t)$ is the latent state at time $t$. Following TI- and PITI-DeepONet~\citep{nayak2026ti,mandl2026piti}, we refer to $F_\phi$ as the latent temporal tangent. The tangent network and the decoder take only the latent state, together with time or the spatial coordinates, as inputs, so all information about the initial condition is carried by the latent state.

The latent dynamics in \cref{eq:latent} are integrated in time from the initial state $z_0$ with a classical numerical scheme. During training, we use the fourth-order Runge--Kutta method (RK4), for which one step of size $h$ reads
\begin{align}
 k_1&=F_\phi(z_n,t_n),&
 k_2&=F_\phi(z_n+\tfrac h2k_1,t_n+\tfrac h2),\nonumber\\
 k_3&=F_\phi(z_n+\tfrac h2k_2,t_n+\tfrac h2),&
 k_4&=F_\phi(z_n+hk_3,t_n+h),\nonumber\\
 z_{n+1}&=z_n+\tfrac h6(k_1+2k_2+2k_3+k_4).
 \label{eq:rk4}
\end{align}
None of the four stages involves the decoder; the cost of an integration step therefore depends on the latent dimension $d_z$ and not on the spatial resolution. The gradients with respect to the network parameters are computed by differentiating through all integration steps, which are implemented as a compiled loop in JAX~\citep{jax2018}. In contrast to autoregressive operators, the predicted field is not passed back through the encoder during the integration.

Since $F_\phi$ defines an ordinary differential equation in continuous time, a trained model can be integrated with a time-integration scheme and a step size that differ from those used in training, and a larger step reduces the number of evaluations of $F_\phi$ at inference. In addition to RK4, we therefore evaluate the trained models with the second-order Adams--Bashforth method (AB2),
\begin{equation}
 z_{n+1}=z_n+h\left(\tfrac32F_n-\tfrac12F_{n-1}\right),
 \label{eq:ab2}
\end{equation}
where $F_n=F_\phi(z_n,t_n)$, and with a predictor--corrector scheme (AB2--AM2), in which the AB2 step in \cref{eq:ab2} gives a prediction $z^{\rm p}_{n+1}$ that is then corrected once with the trapezoidal Adams--Moulton rule,
\begin{equation}
 z_{n+1}=z_n+\tfrac h2\left[F_n+F_\phi(z^{\rm p}_{n+1},t_{n+1})\right].
 \label{eq:am2}
\end{equation}
Since AB2 requires the tangent at the two preceding states, the first step from $z_0$ to $z_1$ of both multistep schemes is taken with RK4. For $M$ steps of equal size, RK4, AB2, and AB2--AM2 require $4M$, $M+3$, and $2M+2$ evaluations of $F_\phi$, respectively.

For four of the five PDEs considered in this work, the tangent does not depend explicitly on time, $F_\phi(z,t)=F_\phi(z)$. A prediction beyond the training interval is then obtained by continuing the integration, and its accuracy depends on whether the latent states reached beyond the training interval lie close to those encountered during training. \Cref{sec:ablation-clock} compares this choice with a tangent network that also takes time as an input. For the forced Navier--Stokes problem, the forcing in \cref{eq:ns} varies in time, and the tangent network therefore receives two additional inputs that describe this variation,
\begin{equation}
 \bm\chi(t)=\left[e^{-\alpha t}\cos(\omega_f t),\ e^{-\alpha t}\sin(\omega_f t)\right]^{\mathsf T},
 \qquad F_\phi(z,t)=f_\phi(z,\bm\chi(t)),
 \label{eq:clock}
\end{equation}
where $\alpha=\omega_f=1/2$ are the decay rate and the frequency of the forcing. These inputs are evaluated at the time of each integrator stage, so the forcing enters the tangent correctly for any choice of scheme and step size.

The decoder has the branch--trunk form of DeepONet,
\begin{equation}
 D_\theta(z,\bm{x})=\sum_{k=1}^{q}b_k(z)\,p_k(\bm{x}),
 \label{eq:decoder}
\end{equation}
where $q$ is the number of basis functions. The branch network maps the latent state to the coefficients $b_k$, and the trunk network maps a spatial coordinate $\bm{x}$ to the basis functions $p_k$. In contrast to Vanilla, the trunk does not take time as an input; the prediction depends on time only through the latent state $z(t)$. In one dimension, the trunk is a single network that takes $x$ as input. In two and three dimensions, the trunk is factorized along the coordinate axes and consists of $d$ separate networks, one for each spatial coordinate. The network for the $j$th coordinate takes the embedded coordinate $\gamma_j(x_j)$ as input, where $\gamma_j$ is a fixed feature embedding such as a set of Fourier features (\cref{tab:features}), and returns $Rq$ outputs $p^{(j)}_{\ell k}$, with $\ell=1,\dots,R$ and $k=1,\dots,q$. The $k$th basis function is obtained by multiplying the outputs with the same indices $(\ell,k)$ across the $d$ coordinates and summing over $\ell$,
\begin{equation}
 p_k(\bm{x})=\sum_{\ell=1}^{R}\prod_{j=1}^{d}
 p^{(j)}_{\ell k}(\gamma_j(x_j)).
 \label{eq:separable}
\end{equation}
Each basis function is thus represented as a sum of $R$ separable terms, and $R$ is referred to as the separation rank. On a tensor grid, each coordinate network is evaluated only at the $N_j$ distinct values of its coordinate, and the basis functions at all $P$ grid points are formed from products of these outputs. This factorization was introduced in separable physics-informed neural networks~\citep{cho2023spinn} and applied to the DeepONet trunk in separable PI-DeepONet~\citep{mandl2025separable}; in both, time is one of the factorized coordinates, whereas in \SLE{} only the spatial coordinates are factorized and time enters through the latent state. The encoder requires the initial condition at the fixed sensor locations, whereas the decoder can be evaluated at arbitrary spatial points. The values of $d_z$, $q$, and $R$, the feature embeddings, and the network sizes are given in \ref{app:training}.

Consider the same training update with $n_s$ initial conditions, $K$ output times, and a spatial tensor grid with $P=\prod_{j=1}^{d}N_j$ points as for Vanilla. The encoder is evaluated $n_s$ times, and with $M$ RK4 steps the tangent network is evaluated $4M$ times for each initial condition; neither cost depends on $P$. The branch network is evaluated at the $n_sK$ latent states that correspond to the output times. Since the trunk does not depend on time, it is evaluated once for all $K$ output times, and its coordinate networks are evaluated at only $\sum_jN_j$ axis positions. On the three-dimensional grid with $N_j=128$ and $K=16$, the coordinate networks are therefore evaluated at 384 axis positions per update, whereas the Vanilla trunk is evaluated at about $3.4\times10^{7}$ space--time points. Forming the basis functions from the factors costs $O(dPqR)$ and is done once per update. The prediction remains an array of size $n_s\times K\times P$, obtained by contracting the branch coefficients with the basis functions at a cost of $O(n_sKPq)$.

The factorization does not reduce every part of the cost. Since the prediction contains $n_s\times K\times P$ values, each obtained as a sum of $q$ products of branch coefficients and basis functions, the memory and the runtime of an update still increase with the number of query points, although more slowly than for Vanilla. In addition, the encoder, the $4M$ evaluations of the tangent network, and the round-trip penalty introduced in \cref{sec:joint} have a cost that is independent of $P$ and has no counterpart in Vanilla. On coarse grids, where the Vanilla trunk is inexpensive, this additional cost can make an update of \SLE{} slower than an update of Vanilla. Finally, the reduction in trunk evaluations requires the query points to form a tensor grid; for scattered points, each coordinate network must be evaluated at every point.

\begin{figure}[!htbp]\centering
\includegraphics[width=\linewidth]{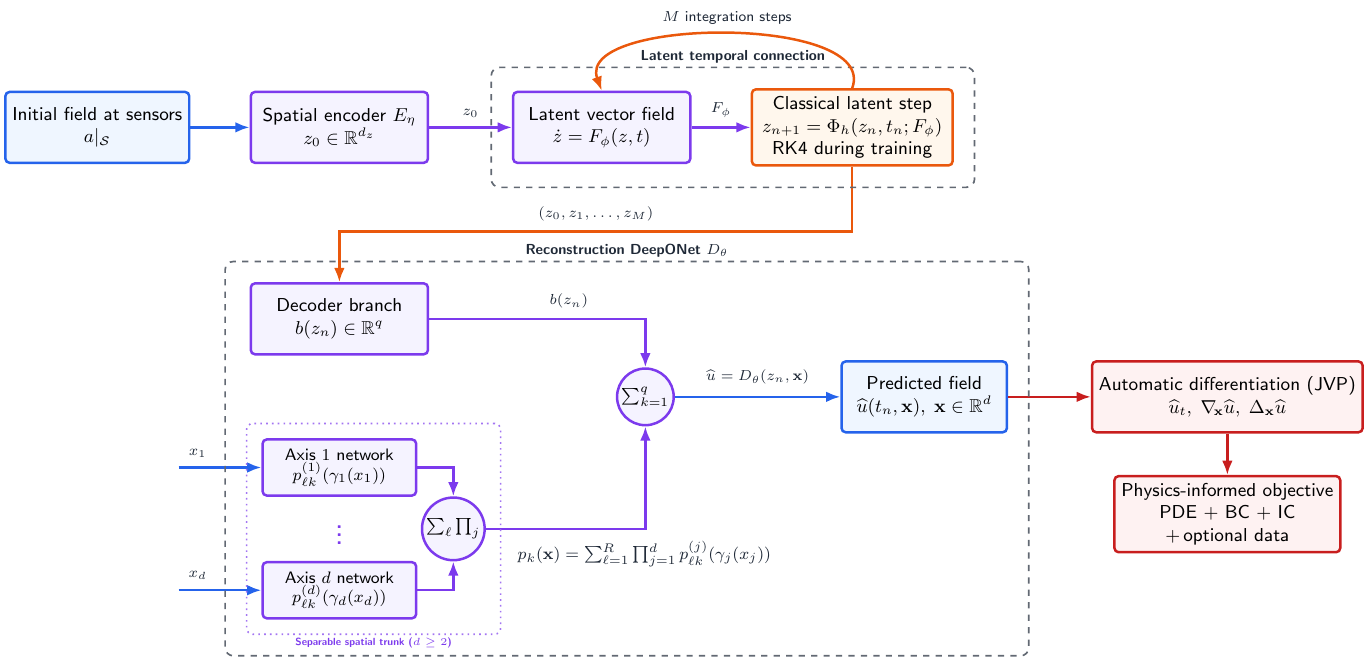}
\caption{Architecture of \SLE. Top: the encoder maps the sensor values of the initial field to the latent state $z_0$, which a classical integrator advances using the learned temporal tangent $F_\phi$. Bottom: the decoder contracts the branch coefficients $b(z_n)\in\R^q$ with a spatial trunk in which each coordinate is processed by its own network, and the rank-$R$ sum of \cref{eq:separable} is formed before the contraction. In physics-informed training, spatial derivatives act on the trunk, and the time derivative is the Jacobian--vector product of \cref{eq:tangent}.}
\label{fig:architecture}\end{figure}

\subsection{Physics-informed time derivative and training objective}\label{sec:joint}
In physics-informed training, the residual of \cref{eq:problem} requires the time derivative and the spatial derivatives of the prediction. Since the decoder in \cref{eq:decoder} does not take time as an input, the time derivative of the prediction follows from the chain rule through the latent state,
\begin{equation}
 \partial_t\widehat u=J_zD_\theta(z,\bm{x})\,F_\phi(z,t)
 =\sum_{k=1}^{q}\left[J_zb(z)\,F_\phi(z,t)\right]_k p_k(\bm{x}),
 \label{eq:tangent}
\end{equation}
where $J_zb(z)\in\R^{q\times d_z}$ is the Jacobian of the branch network with respect to the latent state. We compute the product $J_zb(z)\,F_\phi(z,t)$ with forward-mode automatic differentiation as a Jacobian--vector product, which differentiates the branch network along the direction $F_\phi(z,t)$ at a cost comparable to one evaluation of the branch network, without computing the $q\times d_z$ entries of $J_zb(z)$. \Cref{eq:tangent} is evaluated at the latent states computed by the integrator; the residual therefore constrains the tangent network at these states, but it does not account for the truncation error of the integrator, which depends only on the step size.

The spatial derivatives of the prediction act only on the basis functions $p_k$. With the factorization of \cref{eq:separable}, the derivative of the trunk with respect to $x_j$ requires differentiating only the network of the $j$th coordinate at its $N_j$ axis positions, whereas the Vanilla trunk is differentiated at all $KP$ space--time points. For Navier--Stokes, the spatial derivatives of the periodic vorticity are instead computed with fast Fourier transforms, and the spatial mean of both the predicted vorticity and its time derivative is set to zero (\cref{sec:ns}).

Both \SLE{} and Vanilla are trained by minimizing
\begin{equation}
 \loss=w_d\loss_d+w_r\loss_r+
 w_0\loss_0+w_b\loss_b+w_{\rm rt}\loss_{\rm rt},
 \label{eq:loss}
\end{equation}
where $\loss_d$ is the mean squared error with respect to labeled solution fields, $\loss_r$ is the mean squared residual of the governing equation at the collocation points, $\loss_0$ and $\loss_b$ are the mean squared errors in the initial and boundary conditions, $\loss_{\rm rt}$ is the round-trip penalty defined below, and $w_d$, $w_r$, $w_0$, $w_b$, and $w_{\rm rt}$ are the corresponding weights. In data-driven training, only $\loss_d$ is used. In physics-informed training, $\loss_r$, $\loss_0$, and $\loss_b$ are used without labeled fields; for Navier--Stokes, $\loss_b$ is omitted because the Fourier features of the trunk satisfy the periodic boundary conditions. In the hybrid setting used for KS, $\loss_d$ is added to the physics-informed terms. The weights of each problem are listed in \cref{tab:losses}.

The round-trip penalty is used only by \SLE. The encoder is trained only on initial conditions, and without this penalty nothing requires a latent state $z(t)$ at a later time to coincide with the encoding $E_\eta\big(D_\theta(z(t),\mathcal S)\big)$ of the field decoded from it. The penalty measures this difference,
\begin{equation}
 \widetilde z=E_\eta\big(D_\theta(z,\mathcal S)\big),\qquad
 \loss_{\rm rt}=\mean\left[
 \frac{d_z^{-1}\|\widetilde z-z\|_2^2}{d_z^{-1}\|z\|_2^2+10^{-6}}\right],
 \label{eq:roundtrip}
\end{equation}
where the mean is taken over the latent states at the loss times and over the batch. The penalty does not involve the governing equation and can be used in both data-driven and physics-informed training. \Cref{sec:ablation-rt} compares $w_{\rm rt}=0$ and $w_{\rm rt}=0.01$.

\FloatBarrier
\section{Numerical experiments}\label{sec:results}
\subsection{Evaluation design and metrics}\label{sec:protocol}

We compare Vanilla and \SLE{} on five PDEs: 1D Burgers, 1D Kuramoto--Sivashinsky (KS), 2D Burgers, 2D Navier--Stokes, and 3D heat. We consider both data-driven (DD) and physics-informed (PI) training. For KS, we add labeled data from 200 training trajectories to the physics-informed loss, giving a hybrid setting. We also consider data-driven prediction of 3D phase-field fracture in a heterogeneous composite, with the imposed displacement in place of time. Both Vanilla and \SLE{} use the same data split, reference fields, prediction grid, and update budget for each problem and training setting. We train each Vanilla and \SLE{} model with five independent seeds and retain the checkpoint with the lowest mean space--time relative $L^2$ error on the validation trajectories over the training interval. The learning rate and the initial-condition weight of both models are selected on the training interval. For \SLE{}, we select the latent dimension and the round-trip weight by the validation error over the full test horizon, including the extrapolation interval for PDEs; this requires reference solutions beyond the training interval for the 32 validation trajectories (\cref{sec:ablation-dim}). If the learning rate and the initial-condition weight of both models are also selected on the full horizon, \SLE{} retains the lower validation error in all ten PDE settings (\cref{tab:fullhorizon-selection}). We provide details of data generation, hyperparameter selection, and training configurations in Appendices~\hyperref[app:data]{A} and~\hyperref[app:training]{B}.

\begin{table}[!b]
\centering\small
\caption{Mean relative $L^2$ errors (\%) over the whole trajectory $[0,T]$ and at the endpoint $T$ for the models in \cref{fig:summary}. We average over the test trajectories and five seeds in (a) or three seeds in (b). The improvement in (a) is the percentage decrease in each mean error relative to Vanilla. Bold indicates the lowest error across both panels for each problem, setting, and metric.}
\label{tab:figure3accuracy}

\textbf{(a) Vanilla and SLED}\par\smallskip
\begin{tabular}{@{}llrrrrrrr@{}}
\toprule
 & & & \multicolumn{3}{c}{Whole trajectory} & \multicolumn{3}{c}{Endpoint} \\
\cmidrule(lr){4-6}\cmidrule(lr){7-9}
Problem & Setting & $T$ & Vanilla & SLED & Improvement (\%) & Vanilla & SLED & Improvement (\%) \\
\midrule
Burgers 1D & DD & 3 & 47.07 & 5.03 & 89.3 & 183.08 & \textbf{7.85} & 95.7 \\
 & PI & 3 & 26.41 & \textbf{6.63} & 74.9 & 120.17 & \textbf{14.37} & 88.0 \\
\addlinespace
Kuramoto--Sivashinsky 1D & DD & 15 & 81.87 & 22.97 & 71.9 & 101.28 & 41.32 & 59.2 \\
 & Hybrid & 15 & 78.77 & \textbf{20.91} & 73.5 & 100.22 & \textbf{38.31} & 61.8 \\
\addlinespace
Burgers 2D & DD & 2 & 15.94 & \textbf{10.06} & 36.9 & 52.96 & \textbf{16.19} & 69.4 \\
 & PI & 2 & 13.69 & \textbf{6.43} & 53.0 & 48.68 & \textbf{10.50} & 78.4 \\
\addlinespace
Navier--Stokes 2D & DD & 25 & 45.53 & \textbf{6.95} & 84.7 & 250.45 & \textbf{38.20} & 84.7 \\
 & PI & 25 & 37.26 & \textbf{5.60} & 85.0 & 215.05 & \textbf{24.82} & 88.5 \\
\addlinespace
Heat 3D & DD & 5 & 47.55 & \textbf{6.83} & 85.6 & 179.87 & \textbf{22.83} & 87.3 \\
 & PI & 5 & 44.42 & \textbf{8.89} & 80.0 & 130.95 & \textbf{23.27} & 82.2 \\
\bottomrule
\end{tabular}

\par\medskip
\textbf{(b) Additional 1D baselines}\par\smallskip
\begin{tabular}{@{}lllrr@{}}
\toprule
Problem & Setting & Model & Whole trajectory & Endpoint \\
\midrule
Burgers 1D & DD & TI-DeepONet &   \textbf{3.60} &   14.19 \\
 &  & Latent NO &   25.15 &   113.63 \\
 & PI & PITI-DeepONet &   16.96 &   57.61 \\
 &  & Latent NO &   25.85 &   123.37 \\
\addlinespace
Kuramoto--Sivashinsky 1D & DD & TI-DeepONet &   \textbf{17.15} &   \textbf{35.50} \\
 &  & Latent NO &   78.72 &   100.62 \\
 & Hybrid & PITI-DeepONet &   28.84 &   54.22 \\
 &  & Latent NO &   63.42 &   90.08 \\
\bottomrule
\end{tabular}
\end{table}

For the two 1D problems, we additionally consider TI-DeepONet in DD, PITI-DeepONet in PI or hybrid training, and the coupled DeepONets of PI-Latent-NO in both settings~\citep{nayak2026ti,mandl2026piti,karumuri2026pilatent}. We refer to the latter as Latent NO.

For test trajectory $i$, the relative $L^2$ error at time $t$ and its mean over the $N_{\rm test}$ test trajectories are
\begin{equation}
 e_i(t)=\frac{\|\widehat{\bm u}_i(t)-\bm u_i(t)\|_2}
 {\max(\|\bm u_i(t)\|_2,10^{-12})},\qquad
 \bar e(t)=N_{\rm test}^{-1}\sum_i e_i(t).
 \label{eq:error}
\end{equation}
The whole-trajectory error of trajectory $i$ is formed from the squared errors and the squared reference norms summed over the set $I$ of output times, and it is then averaged over the test trajectories,
\begin{equation}
 E_i(I)=\left[\frac{\sum_{t_k\in I}\|\widehat{\bm u}_i(t_k)-\bm u_i(t_k)\|_2^2}
 {\max(\sum_{t_k\in I}\|\bm u_i(t_k)\|_2^2,10^{-24})}\right]^{1/2},
 \qquad \bar E(I)=N_{\rm test}^{-1}\sum_iE_i(I).
 \label{eq:trajectoryerror}
\end{equation}
We report $\bar e(T)$ and $\bar E([0,T])$ as the endpoint and whole-trajectory errors. Each spatial norm uses the retained grid values or sampled finite-element nodes with equal weight. The field plots use the test trajectory closest to the 25th percentile of the initial-field norm.

\subsection{Accuracy within and beyond the training interval}\label{sec:extrapolation}

\begin{figure}[!t]\centering
\includegraphics[width=.98\linewidth,height=.725\textheight,keepaspectratio]{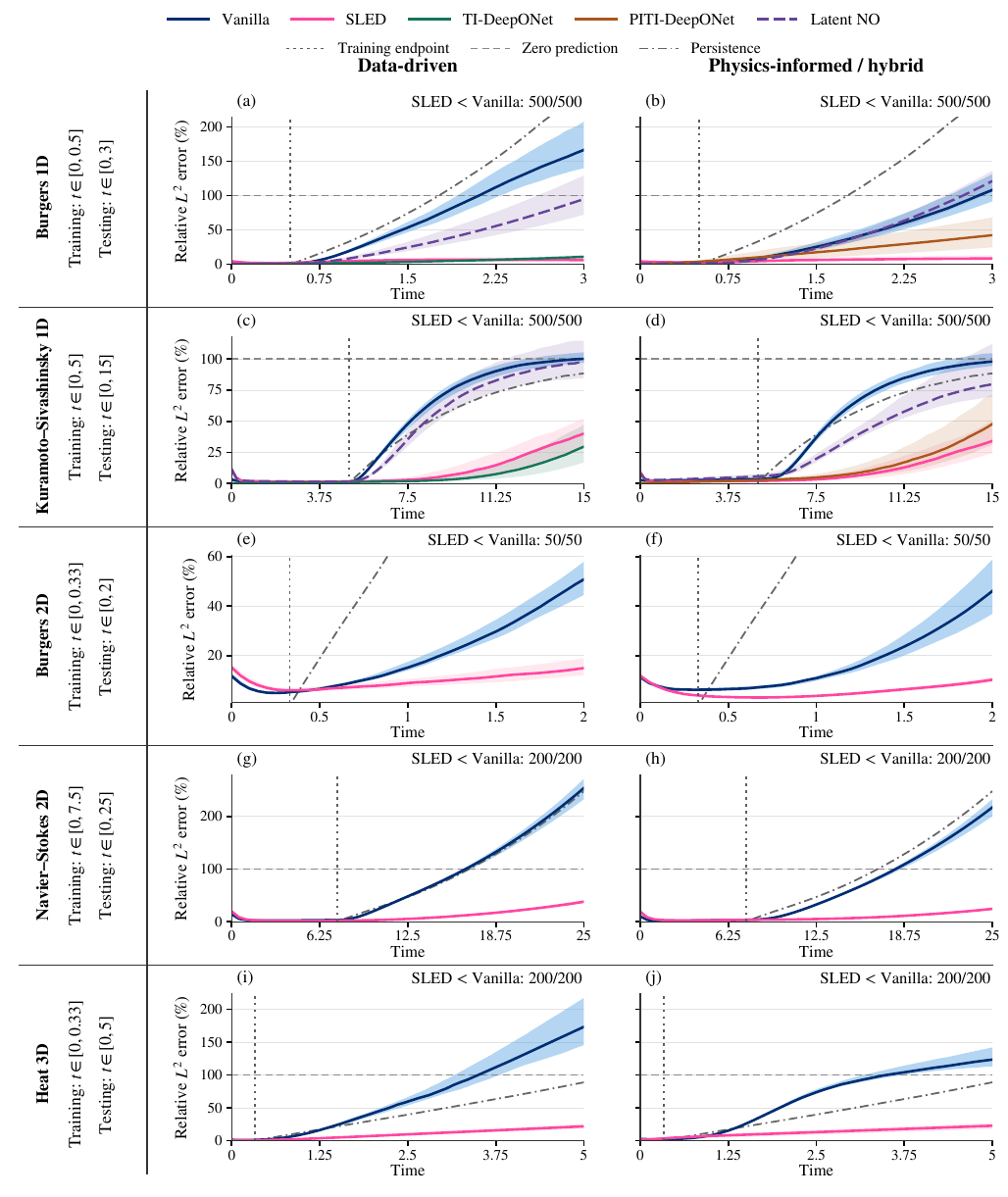}
\caption{         Relative $L^2$ error over time for DD (left) and PI or hybrid (right) training. For KS, the hybrid loss includes 200 labeled trajectories. At each time, we average each trajectory's error over five seeds for Vanilla and \SLE{} and three for the other models. Colored curves and bands show the median and interquartile range across test trajectories. Vertical dotted lines mark the end of the training interval. Gray curves show the median errors for zero prediction and persistence. The latter uses the last reference field in the training interval at all subsequent times. Each panel reports the fraction of test trajectories for which \SLE{} has a lower whole-trajectory error than Vanilla after averaging over seeds. For heat, only the DD models use the amplitude wrapper (\cref{eq:amplitude}).  }
\label{fig:summary}\end{figure}

During the training interval, the error rankings vary between Vanilla and \SLE{}, but the errors are usually of the same order of magnitude. Beyond the training interval, the error curves diverge (\cref{fig:summary}), and \SLE{} yields lower mean endpoint and whole-trajectory errors than Vanilla in all ten PDE comparisons (\cref{tab:figure3accuracy}).

Among the additional 1D baselines, Latent NO shows a pattern similar to that of Vanilla, with errors increasing beyond the training interval. Latent NO gives lower whole-trajectory errors than Vanilla in all four settings and lower endpoint errors in all but the PI case for 1D Burgers. TI-DeepONet gives lower DD whole-trajectory errors than \SLE{} on both problems. The endpoint errors favor \SLE{} for 1D Burgers and TI-DeepONet for KS in DD. \SLE{} gives the lowest mean errors on both metrics for 1D Burgers in the PI setting and for hybrid KS, outperforming PITI-DeepONet in both settings.

\subsection{Cost of a training update versus the number of spatial queries}\label{sec:scalingresults}
We vary the number of PI residual points or DD labeled queries with the batch, sensors, loss times, and model fixed. We measure the time of synchronized optimizer updates and the peak GPU memory allocated by JAX (\ref{app:scaling}).

\begin{table}[!htbp]
\centering\footnotesize
\caption{Time per training update and peak GPU memory of Vanilla relative to \SLE{}. Ratios above one favor \SLE{}. For PI and hybrid training, we report the ratios on the training grid. For DD, we list the training grid (Native) and report the ratios on the largest grid both models completed in all three trials (Shared max.). Each bracket gives the last grid size at which Vanilla is faster on average and the first at which \SLE{} is faster, excluding grids at which the timing ranges overlap or the median times differ by less than 5\%. Grid sizes count spatial queries per input. For heat, only the DD counts include padded cells. For fracture, we count Cartesian points per specimen.}\label{tab:runtimecrossovers}\label{tab:ddscaling}
{
\setlength{\tabcolsep}{3.25pt}
\begin{tabular}{@{}lrrrrrrrr@{}}
\toprule
 & \multicolumn{3}{c}{PI / hybrid} & \multicolumn{5}{c}{Data-driven} \\
\cmidrule(lr){2-4}\cmidrule(l){5-9}
Problem & Bracket & Time & Memory & Native & Bracket & Shared max. & Time & Memory \\
\midrule
Burgers 1D & 2,371--5,623 & 2.31 & 6.41 & 101 & 13,335--31,623 & 1,000,000 & 6.32 & 4.18 \\
KS 1D & 1,000--4,096 & 1.40 & 12.08 & 128 & 13,335--31,623 & 1,000,000 & 6.32 & 4.18 \\
Burgers 2D & 5,184--14,400 & 1.97 & 13.55 & 1,024 & 32,400--72,900 & 1,000,000 & 9.34 & 10.25 \\
Navier--Stokes 2D & 2,304--14,400 & 2.44 & 5.54 & 16,384 & 5,184--14,400 & 419,904 & 22.63 & 57.37 \\
Heat 3D & 5,616--12,288 & 1.63 & 12.58 & 16,384 & 17,408--100,920 & 562,432 & 9.38 & 49.35 \\
Fracture 3D & \multicolumn{3}{c}{\textemdash} & 16,384 & 5,808--13,500 & 75,712 & 6.59 & 95.75 \\
\bottomrule
\end{tabular}}
\end{table}

\SLE{} lowers both update time and memory at the PI and hybrid training grids (\cref{tab:runtimecrossovers}). On the smallest DD grids, the fixed cost of the encoder and the latent integration dominates. The Vanilla/\SLE{} times in ms per update on the smallest tested grids are 1.70/17.64 for 1D Burgers, 1.76/18.12 for KS, 1.91/29.42 for 2D Burgers, 4.74/24.81 for 2D Navier--Stokes, 2.76/31.11 for 3D heat, and 8.83/49.19 for 3D fracture. On the native DD grids used for training, Navier--Stokes and fracture already show an update-time advantage for \SLE{}, while for other problems we see a time advantage only when using more spatial points than are available in the datasets. On the {} training grid used for fracture, an update of Vanilla takes 116.87\,ms and allocates at most 13.32\,GiB, whereas an update of \SLE{} takes 54.80\,ms and allocates at most 0.21\,GiB.

\begin{figure}[!htbp]\centering
\includegraphics[width=.98\linewidth]{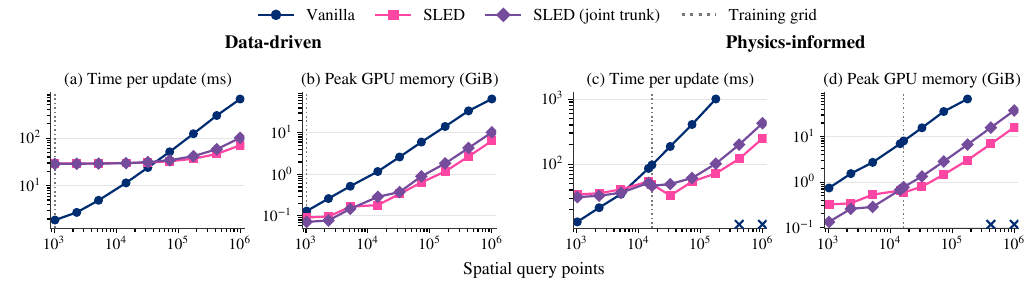}
\caption{Time per training update and peak GPU memory for 2D Burgers with (a,b) DD and (c,d) PI training. We compare Vanilla with \SLE{} using either a separable or a joint spatial trunk. The shaded bands show the range of median update times and peak allocated memory across three trials. Dotted lines mark the training grids. Crosses indicate insufficient GPU memory.}
\label{fig:scaling-burgers2d}
\end{figure}

The joint and separable \SLE{} trunks in \cref{fig:scaling-burgers2d} use the same latent trajectory and evaluate the spatial basis once for all loss times. This alone reduces the cost relative to Vanilla. The separable trunk further reduces the trunk evaluations to the points on each axis, and its cost grows more slowly than that of the joint trunk as the grid is refined.

\subsection[One-dimensional Burgers' equation]{One-dimensional Burgers' equation}\label{sec:burgers1d}

The viscous Burgers' equation arises in models of fluid motion and traffic flow. It describes the competition between nonlinear steepening and viscous diffusion. We consider the periodic problem
\begin{align}
 u_t+uu_x&=\nu u_{xx},&x&\in[0,1],&\nu&=0.01,\nonumber\\
 u(0,x)&=a(x),&u(t,0)&=u(t,1),&u_x(t,0)&=u_x(t,1).
 \label{eq:burgers1d}
\end{align}

Here $u(t,x)$ denotes the velocity, $a(x)$ the initial velocity profile, and $\nu$ the kinematic viscosity. Subscripts denote partial derivatives with respect to time $t$ and position $x$.

We train through $t=0.5$ and evaluate all models up to $t=3$. Fig.~\ref{fig:burgers1d}(a) illustrates the spatiotemporal distribution of the absolute errors for a representative test sample. All models accurately capture the solution profile within the training interval. In the DD setting, Vanilla fails to capture the gradual decay of the velocity profile during extrapolation and eventually predicts opposite-sign velocities near the velocity maximum. Latent NO shows smaller errors but underestimates the velocity near the reference maximum during extrapolation. In the PI setting, Vanilla exhibits smaller errors than Latent NO. The latter underestimates viscous dissipation, retaining nearly twice the reference amplitude at the final time. In both settings, \SLE{} and the respective time-integrated DeepONets closely capture the dissipative behavior of the reference solution throughout the extrapolation interval and yield the lowest extrapolation errors for this sample (\cref{fig:predictions-1d}).


\subsection{One-dimensional Kuramoto--Sivashinsky (KS) equation}\label{sec:ks}

The KS equation arises in models of flame propagation and thin liquid films and exhibits spatiotemporal chaos on sufficiently large domains. It takes the form
\begin{equation}
 u_t+uu_x+u_{xx}+u_{xxxx}=0,\qquad
 x\in[0,6\pi),\qquad u(0,x)=a(x).
 \label{eq:ks}
\end{equation}

Here $u(t,x)$ is a scalar field with initial profile $a(x)$. We impose periodic boundary conditions on $u$ and its first three spatial derivatives. The linear growth rate $k^2-k^4$ is positive for the admissible wavenumbers $|k|=1/3$ and $2/3$ on this domain and negative for $|k|>1$. On this domain, the reference trajectories remain time-dependent throughout the test interval.

\begin{figure}[!htbp]\centering
\includegraphics[width=.98\linewidth]{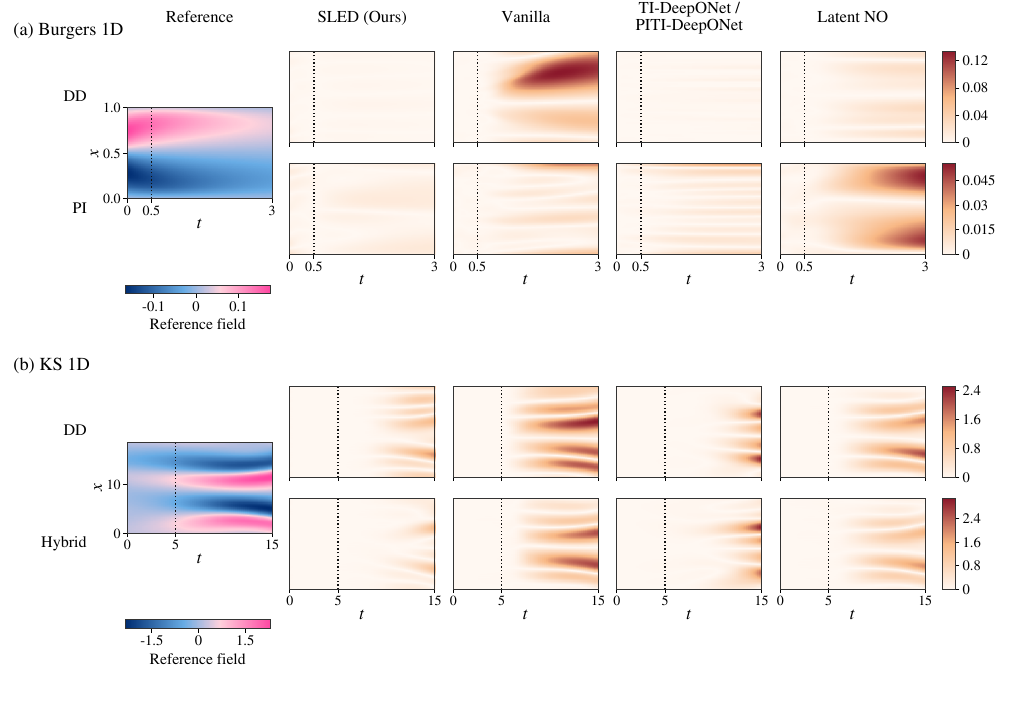}
\caption{Reference solutions and pointwise absolute errors for (a) 1D Burgers and (b) KS. Both rows use the same test trajectory for each problem. The upper row compares the DD models, including TI-DeepONet, and the lower row compares the PI or hybrid models, including PITI-DeepONet. Each row has its own error scale. Dotted lines mark the end of training at $t=0.5$ in (a) and $t=5$ in (b). \Cref{fig:predictions-1d} shows the predictions.}
\label{fig:burgers1d}\label{fig:ks1d}
\end{figure}

We train through $t=5$ and evaluate all models up to $t=15$. Fig.~\ref{fig:ks1d}(b) illustrates the spatiotemporal distribution of the absolute errors for a representative test sample. Although all models accurately capture the solution within the training interval, Vanilla fails to reproduce the growth of the oscillations during extrapolation in both settings. Latent NO captures the solution's spatial structure but underestimates its amplitude. In comparison, TI-DeepONet and PITI-DeepONet initially capture the solution's evolution accurately but overestimate the amplitude of the oscillations at later times. \SLE{} exhibits comparatively slower error growth, although discrepancies in the amplitude and location of the extrema become apparent toward the end of the extrapolation interval (Fig.~\ref{fig:predictions-1d}).

\subsection[Two-dimensional Burgers' equation]{Two-dimensional Burgers' equation}\label{sec:burgers2d}

The 2D scalar Burgers' equation models nonlinear transport in a viscous medium. We consider
\begin{equation}
 u_t+u(u_x+u_y)=0.01(u_{xx}+u_{yy}),\qquad
 \quad(x,y)\in[0,32/31)^2,\qquad u(0,x,y)=a(x,y),
 \label{eq:burgers2d}
\end{equation}

where $u(t,x,y)$ is the scalar field and $a(x,y)$ is its initial distribution. The advecting velocity is $(u,u)$ and the viscosity is $0.01$. The field and its first spatial derivatives are periodic in both directions~\citep{karumuri2026pilatent}.

\begin{figure}[!htbp]\centering
\includegraphics[width=.98\linewidth]{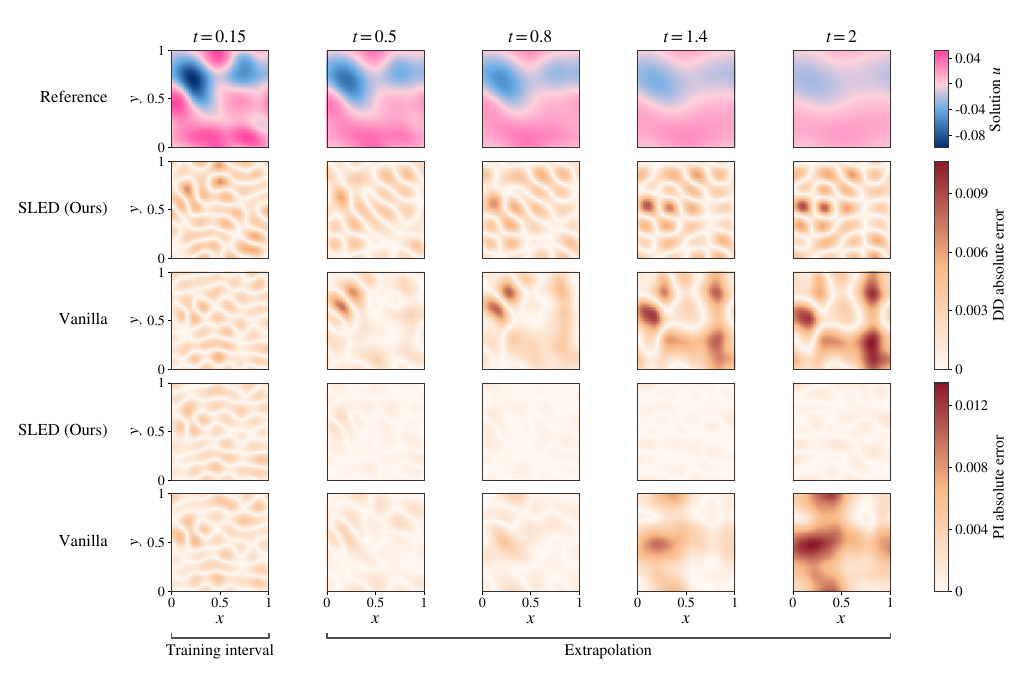}
\caption{Reference solution and pointwise absolute errors for 2D Burgers on the $64\times64$ test grid. Rows 2--3 show the DD errors and rows 4--5 the PI errors. Within each pair, \SLE{} and Vanilla share a color scale. The first snapshot lies within the training interval $[0,0.33]$ and the remaining four lie in the extrapolation interval.}
\label{fig:burgers2d}
\end{figure}

We train through $t=0.33$ and evaluate both models up to $t=2$. Fig.~\ref{fig:burgers2d} illustrates the spatial distribution of the absolute errors for a representative test sample. In both settings, Vanilla exhibits increasingly pronounced localized errors during extrapolation. In PI training, the \SLE{} error decreases from its value at $t=0$ and continues to decrease shortly after the end of the training interval. The error at $t=0$ arises from the reconstruction of the initial condition through the latent state; as shown in \cref{sec:ablation-dim}, a larger latent dimension reduces this error but does not necessarily reduce the extrapolation error.

\subsection[Two-dimensional Navier--Stokes equations]{Two-dimensional Navier--Stokes equations}\label{sec:ns}

The Navier--Stokes equations describe the motion of a viscous fluid. For 2D incompressible flow on the periodic unit square, we write the equations in vorticity form as
\begin{align}
 \omega_t+\bm v\cdot\nabla\omega&=\nu\Delta\omega+f(t,x,y),
 &\nu&=10^{-3},\nonumber\\
 -\Delta\psi&=\omega,\qquad \bm v=(\psi_y,-\psi_x),
 &\omega(0,x,y)&=a(x,y),\label{eq:ns}\\
 f(t,x,y)&=0.1e^{-t/2}\cos(t/2)
 [\sin(2\pi(x+y))+\cos(2\pi(x+y))].\nonumber
\end{align}

Here $\omega$ denotes the vorticity, $\psi$ the stream function, and $\bm v$ the velocity. $\nu$ is the kinematic viscosity, $f$ is the prescribed forcing, and $a$ is the initial vorticity. Both models project the vorticity onto fields of zero spatial mean.

\begin{figure}[!htbp]\centering
\includegraphics[width=.98\linewidth]{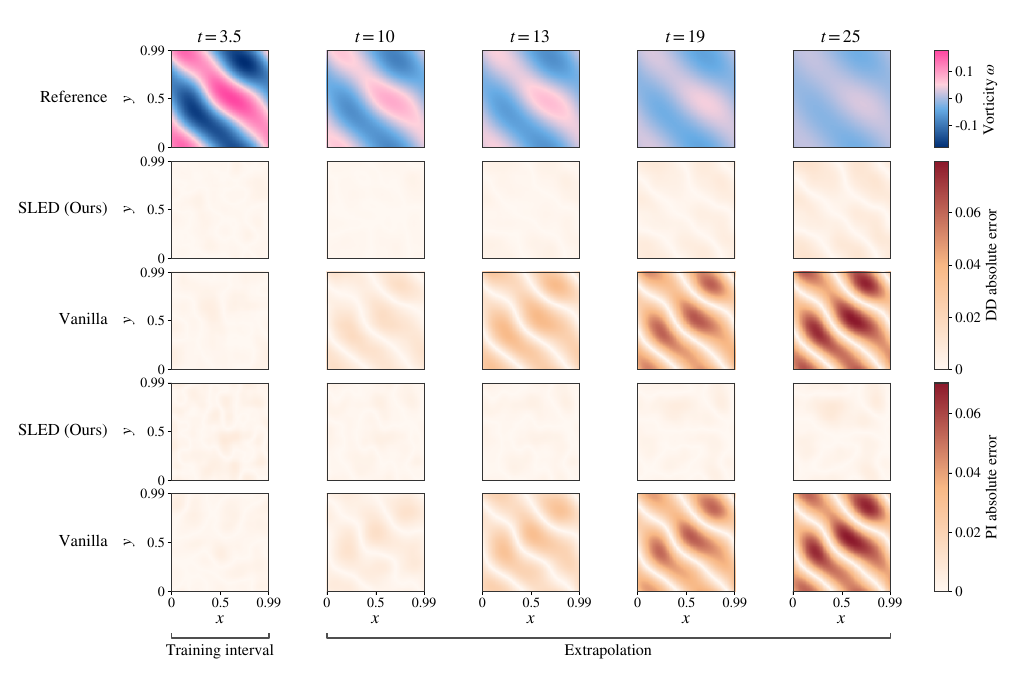}
\caption{Reference vorticity and pointwise absolute errors for the forced 2D Navier--Stokes equations on the $128\times128$ test grid. Rows 2--3 show the DD errors and rows 4--5 the PI errors. Within each pair, \SLE{} and Vanilla share a color scale. The first snapshot lies within the training interval $[0,7.5]$ and the remaining four lie in the extrapolation interval.}
\label{fig:ns2d}
\end{figure}

We train through $t=7.5$ and evaluate both models up to $t=25$. As in 2D Burgers, \SLE{} exhibits relatively high initial reconstruction errors that decrease within the first part of the training interval (Fig.~\ref{fig:summary}(g,h)). Fig.~\ref{fig:ns2d} illustrates the spatial distribution of the absolute errors for a representative test sample. Although Vanilla captures the spatial structure of the vorticity field in both settings, it fails to reproduce its gradual decay during extrapolation. Consequently, the prediction errors retain the characteristic diagonal bands of the reference solution. In comparison, \SLE{} closely captures the vorticity field's decay, particularly in the PI setting.

\subsection[Three-dimensional heat]{Three-dimensional heat}\label{sec:heat}

We consider a solid with an L-shaped cross-section and a surface held at zero temperature. The heat equation on this domain is
\begin{align}
 \Omega&=\{(x,y,z)\in[0,1]^3:x\leq\tfrac12\ \text{or}\ y\leq\tfrac12\},\nonumber\\
 u_t&=\alpha_xu_{xx}+\alpha_yu_{yy}+\alpha_zu_{zz},
 &\alpha_x=\alpha_y&=31^{-2},\quad\alpha_z=15^{-2},\label{eq:heat}\\
 u(0,\bm{x})&=a(\bm{x}),&u|_{\partial\Omega}&=0.\nonumber
\end{align}

Here $u(t,\bm{x})$ is the temperature at position $\bm{x}$, $a(\bm{x})$ is the initial temperature, and $\partial\Omega$ is the boundary of the solid. The thermal diffusivities $\alpha_x$, $\alpha_y$ and $\alpha_z$ follow from mapping grid-index coordinates to the unit cube (\ref{app:heat}).

\begin{figure}[!htbp]\centering
\includegraphics[width=.98\linewidth]{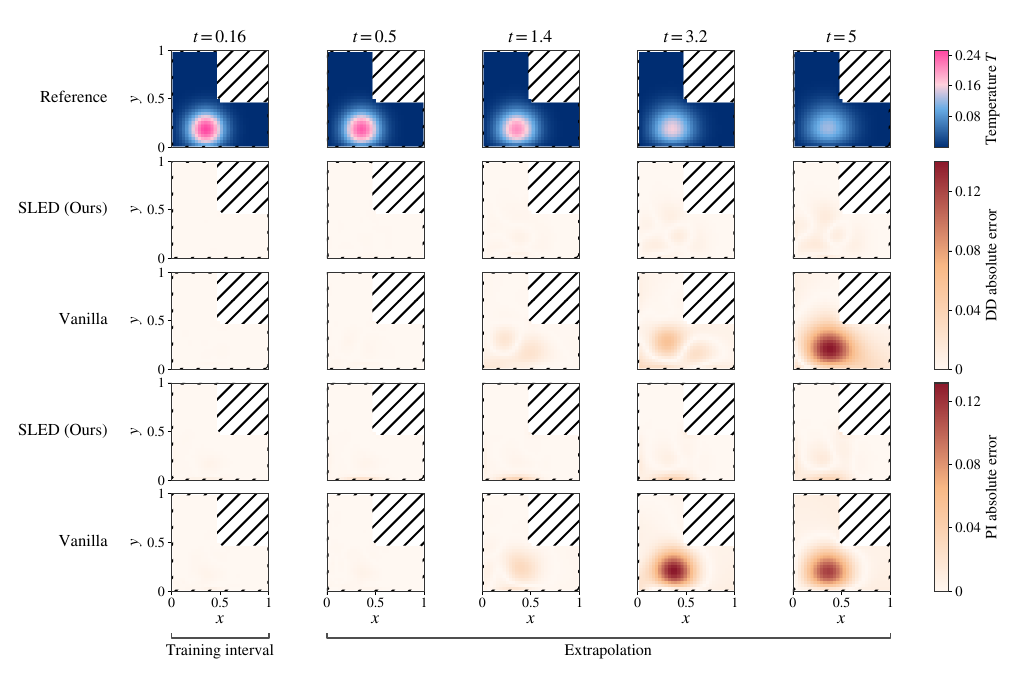}
\caption{Reference temperature and pointwise absolute errors in the plane $z=0.5$. Hatching marks the portion outside the solid. Rows 2--3 show the DD errors with the amplitude wrapper and rows 4--5 the PI errors without it. Each pair shares a color scale. Only the first snapshot lies within the training interval $[0,0.33]$.}
\label{fig:heat3d}
\end{figure}

We train through $t=0.33$ and evaluate both models up to $t=5$. Fig.~\ref{fig:heat3d} illustrates the spatial distribution of the absolute errors along the $xy$ slicing plane at $z=0.5$. Both models accurately capture the temperature distribution within the training interval. During extrapolation, however, Vanilla does not reproduce the decay of the temperature field. Its largest errors lie near the center of the initial Gaussian. For one test input, the reference temperature at this point is $0.125$ at $t=5$, whereas the five DD models of Vanilla predict values between $-0.015$ and $0.142$ and the five PI models predict values between $-0.059$ and $0.021$. The PI models therefore predict a decay that is too fast, and four of the ten models predict negative temperatures. In both settings, the mean endpoint error of Vanilla exceeds that of the zero prediction (\cref{tab:figure3accuracy}). In comparison, \SLE{} closely captures the gradual diffusion of the temperature field in both settings. In the PI setting, \SLE{}'s median relative error remains below Vanilla's from $t=0.95$ onward (Fig.~\ref{fig:summary}(j)).

To enforce proportionality to the initial-field amplitude at inference, we use
\begin{equation}
 A=\|a\|_\infty,\qquad
 \widehat u(t,\bm{x};a)=A\,\mathcal G_\theta[a/A](t,\bm{x}).
 \label{eq:amplitude}
\end{equation}

Here, $\mathcal G_\theta$ is the trained operator. For zero input, the wrapper returns the zero field. We apply this wrapper to both DD models for \cref{tab:figure3accuracy} and retain the raw amplitudes for PI, as the extrapolation errors of both PI models are much less sensitive to amplitude normalization. For DD \SLE{}, the improvement arises primarily from small-amplitude initial conditions, where even small absolute prediction errors yield large relative errors as the temperature field decays (\ref{app:test-distributions}).

\subsection[Three-dimensional fracture]{Three-dimensional fracture}\label{sec:fracture}

We consider crack propagation in a three-dimensional notched specimen under tensile loading to assess the accuracy and the training cost of \SLE{} when the imposed displacement takes the place of time. The input vector $\bm\mu$ specifies the notch height $h_{\rm n}$ and the horizontal positions of four circular inclusions. The reference solution~\citep{liuFractureDataset} satisfies the quasi-static equilibrium equation and the AT2 phase-field equation,

\begin{align}
 \nabla\cdot\big([(1-d)^2+\kappa]\bm\sigma_0(\bm u)\big)&=0,\nonumber\\
 \left(\frac{G_c}{\ell}+2H\right)d-G_c\ell\Delta d&=2H,
 &H(\bm x,\lambda)&=\max_{s\leq\lambda}\psi_0^+(\bm\varepsilon(\bm u(s))).
 \label{eq:fracture}
\end{align}

Here $\bm u$ denotes the displacement, $\bm\varepsilon$ the strain tensor, and $\bm\sigma_0$ the stress in the undamaged material. The damage variable $d$ varies from zero in intact material to one in fully fractured material. $G_c$ is the fracture toughness, $\ell$ the regularization length, and $\kappa$ the residual stiffness. The history variable $H$ is the maximum tensile strain energy density $\psi_0^+$ attained at each point up to the current load. The load parameter $\lambda=\bar u_y/0.02\in[0,1]$ denotes the normalized imposed displacement.

We train both models on damage fields interpolated onto a Cartesian grid so that \SLE{} can exploit its factorized trunk. We evaluate both models at 4,096 sampled finite-element nodes per specimen. The test specimens differ in geometry from the training specimens but follow the same loading path. The \SLE{} decoder for the damage field is
\begin{equation}
 \widehat d(\lambda,\bm x;\bm\mu)=\sigma\!\left[\beta_0+q^{-1/2}\sum_{k=1}^{q}b_k(z,\bm\mu)
 \displaystyle\sum_{\ell=1}^{R}p^{(1)}_{\ell k}(x_1)p^{(2)}_{\ell k}(x_2,x_2-h_{\rm n})p^{(3)}_{\ell k}(x_3)\right],
 \label{eq:fractureTL}
\end{equation}

where $\sigma$ is the logistic function, and $\beta_0$ is a learned bias. The $y$-trunk receives both the vertical coordinate and its offset from the notch height. The latent dynamics depend on the specimen geometry and the applied load (\ref{app:fracture-training}).

We define the crack region as the set of sampled nodes with $d\geq0.95$. We take the largest $x$-coordinate of these nodes as the crack-front position, using the notch tip if no such node lies ahead. We report the absolute error in this position and the intersection over union (IoU) of the predicted and reference regions. We set the IoU to one if both regions are empty. Since neither model enforces damage irreversibility, we also record the fraction of sampled nodes at which the predicted damage decreases by more than $10^{-2}$ between successive loads.

\begin{figure}[!htb]\centering
\includegraphics[width=.98\linewidth]{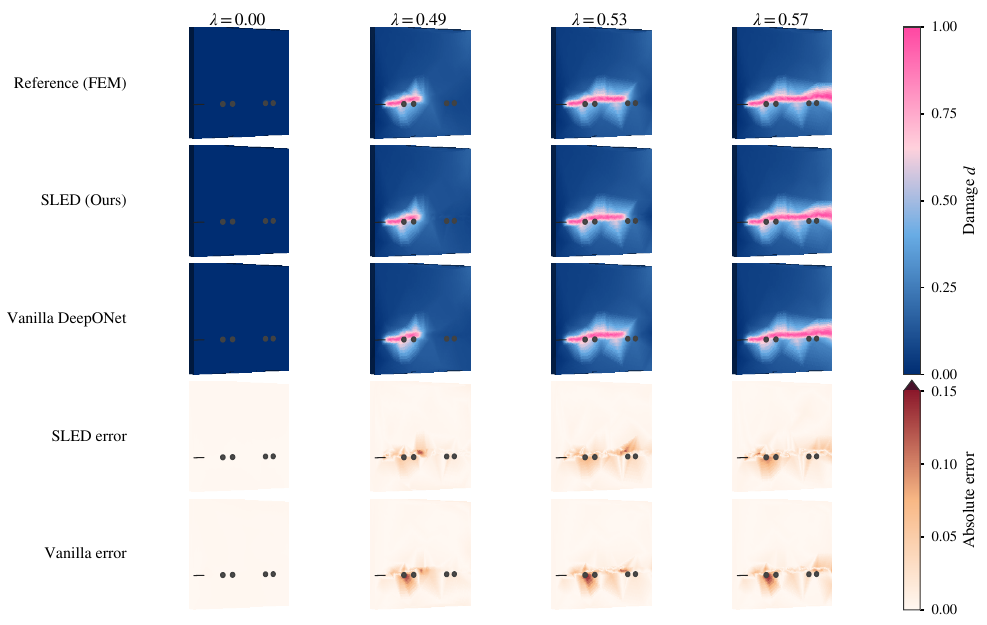}
\caption{Damage fields reconstructed from the sampled finite-element nodes of one test specimen at four normalized loads $\lambda$. The reference and both predictions share a linear scale from zero to one. The last two rows show the absolute errors. The triangle on the color bar indicates errors above $0.15$.  }
\label{fig:fracture}
\end{figure}

\begin{figure}[!htb]\centering
\includegraphics[width=.98\linewidth]{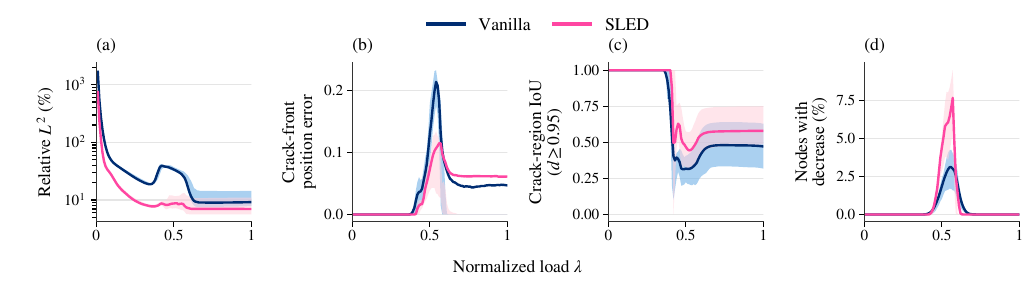}
\caption{Damage and crack-front predictions as functions of the normalized load $\lambda$. Panel (a) shows the median relative $L^2$ error in the damage field on a logarithmic scale. The curves start at $\lambda=0.01$ because the initial reference norm is nearly zero. Panels (b)--(d) show the mean absolute error in crack-front position, the mean intersection over union (IoU) of the predicted and reference crack regions ($d\geq0.95$), and the mean percentage of nodes where predicted damage decreases by more than $10^{-2}$ between successive loads, respectively. We average over five seeds per specimen before computing these statistics and the shaded interquartile ranges across the 220 test specimens.}
\label{fig:fracture-metrics}
\end{figure}

Fig.~\ref{fig:fracture} illustrates the evolution of the damage field for a representative test specimen. Both models capture the crack deflection above the inclusions as it propagates from the notch tip. Vanilla shows larger errors near the two inclusions closest to the notch. As the crack begins to propagate, the median relative $L^2$ error increases sharply for Vanilla but changes little for \SLE{} (Fig.~\ref{fig:fracture-metrics}(a)). \SLE{} also gives a smaller peak error in crack-front position and greater overlap with the reference crack region (Fig.~\ref{fig:fracture-metrics}(b,c)). However, Vanilla locates the front slightly more accurately at the final load. Decreases of the predicted damage larger than $10^{-2}$ between successive loads occur only during crack propagation, for $0.4\lesssim\lambda\lesssim0.65$ (Fig.~\ref{fig:fracture-metrics}(d)). Their fraction is largest near $\lambda=0.57$, at $7.66\%$ of the nodes for \SLE{} and $3.11\%$ for Vanilla. Decreases larger than $10^{-6}$ occur at 40--55\% of the nodes for both models once the crack has propagated, and nearly all of these nodes already have damage above 0.05. Over the 220 test specimens and five seeds, the mean relative $L^2$ error along the entire loading path is $20.08\%$ for Vanilla and $12.89\%$ for \SLE{}, and \SLE{} has the lower seed-averaged error for 199 of them. At the final load, the corresponding mean errors are $15.29\%$ and $12.83\%$. These two models are not matched in size: \SLE{} has 2,319,485 trainable parameters and Vanilla has 131,529 (\cref{tab:architecture}).

\subsection{Inference step sizes and integrators}\label{sec:step-study}

\begin{figure}[!htb]\centering
\includegraphics[width=.98\linewidth]{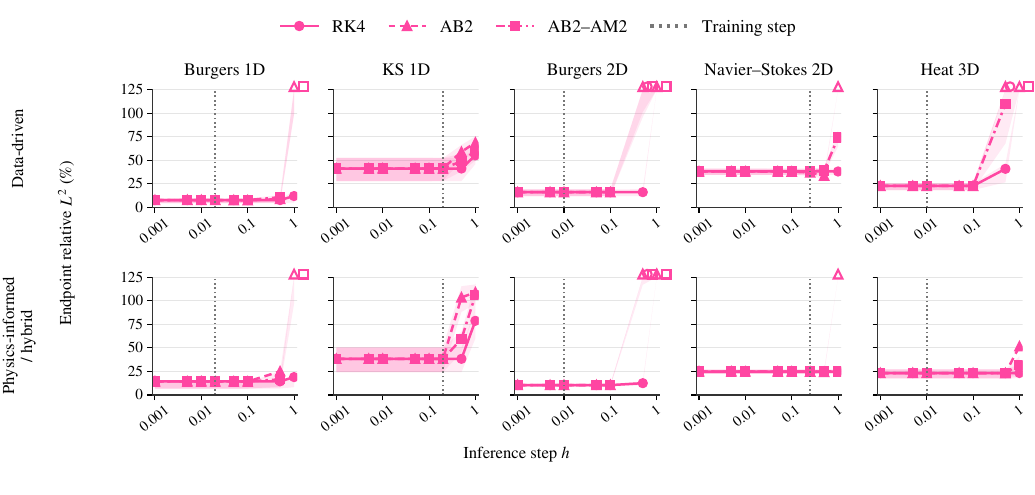}
\caption{Endpoint relative $L^2$ error of \SLE{} as a function of the inference step $h$. We use the same trained weights for RK4, AB2, and AB2--AM2. Curves and bands show the mean and interquartile range across test trajectories after averaging each trajectory's error over five seeds. Dotted lines mark the training steps. Open symbols above the axes indicate mean errors exceeding $125\%$.}
\label{fig:integrator-all}
\end{figure}

At the training step and at smaller step sizes, RK4, AB2 and AB2--AM2 yield similar mean endpoint errors (Fig.~\ref{fig:integrator-all}). In all ten cases, increasing $h$ to the next larger step tested changes the mean endpoint error of RK4 by at most $0.04$ percentage points. As $h$ increases, AB2 and AB2--AM2 generally lose accuracy sooner than RK4. These results suggest that the learned temporal tangent can be integrated with a different scheme at inference with little change in accuracy, provided that the step size is sufficiently small.

\subsection{Inference wall time}\label{sec:inference-timing}

\Cref{tab:inference-timing} compares the inference times of Vanilla, \SLE{}, and the numerical solvers for a single input and the entire test set. We perform all computations on a single GPU using one trained checkpoint per model. For each PDE, we time \SLE{} with RK4 at the training step and at the largest tested step that yields finite predictions and keeps the mean endpoint error within $1\%$ of its value at the training step for each of the five seeds. We choose the internal step sizes of the numerical solvers according to their respective stability bounds, including the Courant--Friedrichs--Lewy condition for advection. The solvers return the solutions at the same output times as the neural operators. For heat, we employ the amplitude wrapper in both settings (\ref{app:inference-timing}).

\begin{table}[!htb]
\centering\footnotesize
\caption{Inference time (ms) on a single GPU for one input and for the full test set of $B$ inputs. Each call returns $K$ snapshots at intervals of $h$, the \SLE{} integration step. An asterisk marks the training step or load increment. The numerical solvers use internal steps $\Delta t$ and return the solution at the same output times. We use classical RK4 except for KS, where we use integrating-factor RK4. Dashes indicate that no fracture solver was timed. When both training settings use the same $h$, we average their median times, which differ by less than $5\%$ on the original grids. The original grid has $P$ points per input, including padded cells for heat. For fracture, $P$ counts sampled finite-element nodes. The finer grids contain $10^6$ points for both Burgers equations, KS, and Navier--Stokes, $138\times138\times70$ points for heat, and $126\times126\times63$ Cartesian cell centers for fracture. Within each row, bold indicates the fastest method for each grid and batch size.}\label{tab:inference-timing}
{
\setlength{\tabcolsep}{2pt}
\begin{tabular*}{\linewidth}{@{\extracolsep{\fill}}l*{13}{r}@{}}
\toprule
 & & & & & & \multicolumn{6}{c}{Original test grid} & \multicolumn{2}{c}{Finer grid} \\
\cmidrule(lr){7-12}\cmidrule(l){13-14}
 & & & & & & \multicolumn{3}{c}{One input} & \multicolumn{3}{c}{Full test set} & \multicolumn{2}{c}{One input} \\
\cmidrule(lr){7-9}\cmidrule(lr){10-12}\cmidrule(l){13-14}
Problem & $P$ & $B$ & $h$ & Solver $\Delta t$ & $K$ & Vanilla & SLED & Solver & Vanilla & SLED & Solver & Vanilla & SLED \\
\midrule
Burgers 1D & 101 & 500 & $0.02^{*}$ & 0.00593 & 151 & \textbf{3.25} & 10.30 & 58.71 & \textbf{3.73} & 30.55 & 64.80 & 5,074.53 & \textbf{43.28} \\
 &  &  & $0.1$ & 0.00593 & 31 & \textbf{0.86} & 2.29 & 50.35 & \textbf{0.91} & 6.43 & 56.53 & 1,041.14 & \textbf{32.72} \\
 &  &  & $0.5$ & 0.00593 & 7 & \textbf{0.28} & 0.68 & 48.50 & \textbf{0.29} & 1.62 & 54.76 & 236.11 & \textbf{31.10} \\
\addlinespace[2pt]
KS 1D & 128 & 500 & $0.2^{*}$ & 0.0667 & 76 & \textbf{1.75} & 5.42 & 19.37 & \textbf{1.99} & 15.52 & 19.90 & 2,556.99 & \textbf{36.90} \\
 &  &  & $0.5$ & 0.0714 & 31 & \textbf{0.87} & 2.33 & 17.63 & \textbf{0.95} & 6.48 & 18.24 & 1,043.42 & \textbf{32.62} \\
\addlinespace[2pt]
Burgers 2D & 4,096 & 50 & $0.01^{*}$ & 0.00826 & 201 & 22.85 & \textbf{16.04} & 53.35 & \textbf{23.06} & 36.22 & 69.53 & 5,063.40 & \textbf{21.73} \\
 &  &  & $0.1$ & 0.00826 & 21 & 2.64 & \textbf{1.94} & 41.66 & \textbf{2.85} & 4.17 & 53.68 & 532.77 & \textbf{3.88} \\
\addlinespace[2pt]
Navier--Stokes 2D & 16,384 & 200 & $0.25^{*}$ & 0.0196 & 101 & 70.02 & \textbf{10.22} & 261.16 & 87.67 & \textbf{36.17} & 3,114.20 & 4,179.35 & \textbf{17.00} \\
 &  &  & $1$ & 0.0196 & 26 & 18.44 & \textbf{2.95} & 257.18 & 24.16 & \textbf{11.09} & 3,070.20 & 1,006.58 & \textbf{6.89} \\
\addlinespace[2pt]
Heat 3D & 16,384 & 200 & $0.01^{*}$ & 0.227 & 501 & 149.43 & 41.70 & \textbf{34.76} & 189.66 & \textbf{118.84} & 186.33 & 11,639.34 & \textbf{55.81} \\
 &  &  & $0.1$ & 0.227 & 51 & 15.45 & 4.71 & \textbf{4.19} & 19.89 & \textbf{12.99} & 20.46 & 1,244.78 & \textbf{9.47} \\
 &  &  & $0.5$ & 0.227 & 11 & 3.57 & \textbf{1.30} & 1.61 & 4.84 & \textbf{3.35} & 6.81 & 256.39 & \textbf{5.47} \\
\addlinespace[2pt]
Fracture 3D & 4,096 & 220 & $0.01^{*}$ & \textemdash & 101 & 10.79 & \textbf{10.45} & \textemdash & 2,372.06 & \textbf{312.62} & \textemdash & 2,262.36 & \textbf{333.83} \\
\bottomrule
\end{tabular*}
\par\smallskip Classical RK4 for KS at $h=0.2$ with $\Delta t\approx 7.1403\times10^{-5}$ takes 16,705.73\,ms for one input and 17,153.25\,ms for the full test set.}
\end{table}

For both 1D problems, Vanilla requires less inference time than \SLE{} on the original test grids, as the cost of integrating the latent dynamics outweighs the savings in trunk evaluations. For 2D Burgers, \SLE{} is faster for a single input. However, since Vanilla reuses the space--time basis across initial conditions, its inference time increases only marginally when evaluating the entire test set. \SLE{} shares the spatial basis across inputs but advances a separate latent trajectory for each initial condition to obtain the time-dependent branch coefficients. For Navier--Stokes and heat, \SLE{} is faster both for one input and for the full test set. On the finer grids, \SLE{} requires less time than Vanilla for a single input across all five PDEs. These finer-grid timings measure cost only; the accuracy of the predictions on these grids is not assessed, because no reference solutions are available at these resolutions.

For the fracture problem, the irregular distribution of the finite-element nodes limits the computational advantage of trunk factorization. Consequently, both models exhibit comparable inference times for a single specimen. Since the nodal coordinates vary from one specimen to another, Vanilla evaluates its trunk at each load for each specimen. However, \SLE{} reuses the spatial basis across all load increments for each specimen and reduces the time for full test set evaluations.

\SLE{} also requires less inference time than the numerical solvers for both Burgers equations, KS, and Navier--Stokes. For heat, the relatively coarse spatial discretization and small thermal diffusivities permit large integration steps. Consequently, a large fraction of the computational cost arises from evaluating and storing the solution at the required output times. For Navier--Stokes, in contrast, time integration accounts for most of the computational cost, and \SLE{} is faster than the solver by a factor of about 25 for one input. Refining the spatial grid for heat would increase the cost of the explicit numerical solver, because the stable time step decreases with the grid spacing. For \SLE{}, spatial refinement increases only the cost of reconstructing the solution, leaving the cost of integrating the latent dynamics unchanged.



\section{Ablation studies}\label{sec:ablations}
Each ablation uses three seeds, in-domain validation for checkpoint selection, and the test sets and metrics of \cref{sec:protocol}.

\subsection{Latent dimension and initial-field reconstruction}\label{sec:ablation-dim}

The effect of the latent dimension $d_z$ on prediction error varies across the five PDEs (\cref{tab:ablation-dim}). Increasing $d_z$ can improve the reconstruction of the initial condition and reduce the error within the training interval, sometimes at the expense of endpoint accuracy. We therefore select $d_z$ for each \SLE{} model in \cref{tab:figure3accuracy} and Fig.~\ref{fig:summary} by minimizing the validation error over the full horizon, including the extrapolation interval. This choice affects the comparison with Vanilla. If $d_z$ were instead selected by the error within the training interval, \SLE{} would retain the lower endpoint error in nine of the ten settings in \cref{tab:ablation-dim}. For 2D Burgers DD, the selected dimension would be $d_z=100$, with a mean endpoint error of $158.00\%$ over three seeds, compared with $50.36\%$ for Vanilla over the same three seeds (\cref{tab:ablation-params}).

The relatively large initial reconstruction errors of \SLE{} are particularly evident for the 2D problems (Fig.~\ref{fig:summary}(e--h)). In the three-seed ablation for Navier--Stokes, increasing $d_z$ from 32 to 100 reduces the mean reconstruction error at $t=0$ from $26.63\%$ to $18.59\%$ in DD and from $25.83\%$ to $17.49\%$ in PI. For 2D Burgers in the PI setting, increasing $d_z$ from 41 to 60 reduces the mean initial reconstruction error from $14.75\%$ to $12.06\%$ but increases the mean endpoint error from $3.64\%$ to $10.75\%$.

\subsection{Round-trip consistency}\label{sec:ablation-rt}

To assess the effect of the round-trip penalty, we train \SLE{} with $w_{\rm rt}=0$ and $w_{\rm rt}=0.01$ using the same three seeds for both weights (\cref{tab:ablation-rt}). For both 1D problems, introducing the penalty in the DD setting reduces the mean endpoint and whole-trajectory errors, with little change in the error over the training interval. The improvement is particularly pronounced for 1D Burgers. For Navier--Stokes, the mean endpoint error decreases in both settings, while the whole-trajectory error changes little.

With $w_{\rm rt}=0.01$, all three 2D Burgers DD runs and one of the three 2D Burgers PI runs failed to train, with errors close to $100\%$; the reported means include these runs. In heat DD and KS hybrid training, the penalty also increases the endpoint error. We therefore assess the penalty separately for each problem and training setting. As with the latent dimension, we select $w_{\rm rt}$ based on the validation error over the full horizon, including the extrapolation interval.

\subsection{Autonomous and time-dependent latent evolution}\label{sec:ablation-clock}

To investigate the effect of explicit time dependence on extrapolation, we train \SLE{} with autonomous and non-autonomous latent dynamics for both 1D problems in the DD setting (\cref{tab:ablation-clock}). Although both formulations yield comparable errors within the training interval, adding time as an input to the latent vector field increases the mean endpoint error {} for 1D Burgers and KS. During extrapolation, the non-autonomous formulation receives time inputs outside the training interval. For both problems, the autonomous tangent gives lower endpoint and whole-trajectory errors for each of the three seeds. For the forced Navier--Stokes equations and the fracture problem, we retain explicit time and load dependence, respectively, to account for the prescribed forcing and loading.

\subsection{Parameter-matched Vanilla DeepONet}\label{sec:ablation-params}

To investigate whether the larger number of trainable parameters in \SLE{} accounts for its improved extrapolation accuracy, we increase the width of the Vanilla networks to approximately match the parameter counts of \SLE{} for 2D Burgers and 3D heat in the DD setting (\Cref{tab:ablation-params}). For both problems, increasing the network width improves the accuracy of Vanilla within the training interval but increases the endpoint and whole-trajectory errors. {} We restrict this comparison to DD training; the projected cost of the parameter-matched PI models is given in \ref{app:ablation-results}.

\begin{table}[!htbp]
\centering\footnotesize
\caption{Effect of the round-trip penalty (top) and explicit time dependence (bottom) on \SLE{}. We report mean relative $L^2$ errors (\%) over the test trajectories and three seeds. Values in each pair follow the order in the panel heading, with the lower error in bold. We use the amplitude wrapper in both heat comparisons.}\label{tab:ablation-rt}\label{tab:ablation-clock}
{
\begin{tabular}{@{}llrrrr@{}}
\toprule
Problem & Setting & $d_z$ & In-domain & Endpoint & Full horizon \\
\midrule
\multicolumn{6}{@{}l}{\textit{Round-trip weight: $0$ / $0.01$}}\\
Burgers 1D & DD & 4 & 3.63 / \textbf{3.51} & 23.24 / \textbf{8.15} & 8.78 / \textbf{5.10} \\
 & PI & 4 & \textbf{4.23} / 4.58 & 12.94 / \textbf{10.91} & 6.21 / \textbf{6.15} \\
KS 1D & DD & 9 & \textbf{2.46} / 2.60 & 44.65 / \textbf{39.62} & 24.38 / \textbf{21.84} \\
 & Hybrid & 9 & \textbf{2.33} / 4.11 & \textbf{34.03} / 44.51 & \textbf{17.89} / 24.89 \\
Burgers 2D & DD & 41 & \textbf{10.63} / 99.91 & \textbf{18.22} / 99.69 & \textbf{10.44} / 99.86 \\
 & PI & 60 & \textbf{8.12} / 41.20 & \textbf{10.75} / 43.82 & \textbf{6.46} / 39.83 \\
Navier--Stokes 2D & DD & 60 & 3.60 / \textbf{3.59} & 47.42 / \textbf{39.78} & 7.23 / \textbf{7.21} \\
 & PI & 60 & \textbf{3.96} / 4.09 & 22.54 / \textbf{20.85} & 5.41 / \textbf{5.39} \\
Heat 3D & DD & 100 & \textbf{0.63} / 0.79 & \textbf{22.03} / 40.15 & \textbf{6.78} / 11.72 \\
 & PI & 81 & \textbf{2.28} / 2.29 & 25.80 / \textbf{21.08} & 8.33 / \textbf{8.15} \\
\midrule \multicolumn{6}{@{}l}{\textit{Time input: autonomous / time-dependent, $w_{\rm rt}=0.01$}}\\
Burgers 1D & DD & 4 & \textbf{3.51} / 3.52 & \textbf{8.15} / 481.95 & \textbf{5.10} / 84.89 \\
KS 1D & DD & 9 & \textbf{2.60} / 2.91 & \textbf{39.62} / 59.75 & \textbf{21.84} / 34.31 \\
\bottomrule
\end{tabular}}
\end{table}
\FloatBarrier

\section{Discussion and conclusions}\label{sec:discussion}\label{sec:conclusions}

In this work, we introduce \SLE{}, a DeepONet architecture that learns the temporal tangent of a low-dimensional latent state and reconstructs the physical solution using a time-independent spatial trunk. We investigate its accuracy and computational efficiency on five time-dependent PDEs and a 3D fracture problem.

Across the five PDEs, the advantage of \SLE{} over Vanilla lies mainly in the extrapolation interval; within the training interval, the two models give errors of the same order. On the two one-dimensional problems, TI-DeepONet attains a lower whole-trajectory error than \SLE{} in data-driven training, while \SLE{} is the most accurate of the tested models in physics-informed and hybrid training. The ablations show that a lower reconstruction error at $t=0$ or a lower error within the training interval does not necessarily reduce the extrapolation error. In the two one-dimensional problems tested, an autonomous latent tangent extrapolates better than one that receives time as an input.

The computational advantage of \SLE{} becomes increasingly apparent as the spatial resolution increases. While integrating latent dynamics adds computational cost, this cost is independent of spatial resolution. Reusing the spatial basis across time and factorizing the trunk along the spatial coordinates reduce the number of trunk evaluations from $KP$ to $\sum_jN_j$ per update. The fracture example shows that the same formulation applies when the solution evolves along a prescribed loading path.

\section{Limitations and future work}\label{sec:limitations}
The comparisons with TI-DeepONet, PITI-DeepONet, and Latent NO are restricted to the two one-dimensional problems, and these baselines were trained with the settings of their original publications, without the hyperparameter search applied to Vanilla and \SLE{}. A further evaluation of TI-DeepONet on two- and three-dimensional problems is needed to determine whether \SLE's lower cost of latent integration comes at the expense of accuracy relative to integrating the physical field.

The latent dimension and the round-trip weight of \SLE{} were selected by the validation error over the full test horizon. This requires reference solutions beyond the training interval for the validation trajectories, which may not be available in applications that require extrapolation. Selecting the latent dimension on the training interval alone can give a substantially larger extrapolation error (\cref{sec:ablation-dim}).

The accuracy of \SLE{} is limited by the reconstruction of the initial condition through the low-dimensional latent state, which produces median errors of about $20\%$ at $t=0$ for Navier--Stokes (\cref{fig:summary}). Beyond the training interval, the error accumulates along the latent trajectory, and the prediction remains reliable only while the latent states stay close to those encountered during training. Residual-based correction of the decoded field during inference, as proposed by Roy et al.~\citep{roy2026anchor}, could be used to detect and reduce this accumulation.

The reduction in trunk evaluations requires the query points to form a tensor grid. Unstructured meshes, as in the fracture example, require either interpolation onto a Cartesian grid for training or evaluation of each coordinate network at every point. The data-driven scaling studies on grids finer than the stored solutions use interpolated labels and therefore measure cost only; assessing the accuracy on these grids would require reference solutions computed at the corresponding resolutions.

In the fracture example, neither model enforces the irreversibility of damage, and during crack propagation \SLE{} predicts decreases larger than $10^{-2}$ at more nodes than Vanilla. Only monotonic loading is considered, and the two models are not matched in size. Enforcing irreversibility in the latent dynamics or in the decoder, and extending the formulation to unloading and cyclic loading, are directions for future work.


\section*{CRediT authorship contribution statement}
\noindent \textbf{Tej Sai Kakumanu:} Conceptualization, Methodology, Software, Investigation, Formal analysis, Data curation, Visualization, Writing -- original draft. \\
\noindent \textbf{Somdatta Goswami:} Conceptualization, Methodology, Supervision, Resources, Writing -- review \& editing. 

\section*{Declaration of competing interest}
\noindent The authors declare that they have no competing interests.

\section*{Declaration of generative AI and AI-assisted technologies in the manuscript preparation process}
\noindent During the preparation of this work the authors used ChatGPT to help write code for the analysis and plotting scripts and both ChatGPT and Claude to assist with language editing of the manuscript. After using these, the authors reviewed and edited the content as needed and take full responsibility for the content of the published article.  

\section*{Acknowledgments}
\noindent SG acknowledges partial support from the National Science Foundation (NSF) under Grant Nos. 2438193 and 2436738. The authors thank the Unity research computing cluster at the University of Massachusetts for providing the GPU resources  for this project. The authors also thank Zhan Liu and Abhinav Gupta for the  phase-field fracture data and documentation.
 
\section*{Data availability}
\noindent The code, trained model weights, metric arrays, and figure scripts needed to reproduce all tables and figures will be made publicly available at \url{https://github.com/Centrum-IntelliPhysics/Separable-Latent-Evolution-DeepONet} upon publication. The PDE datasets were generated as described in \ref{app:data}. The fracture dataset is available from \citep{liuFractureDataset} \url{https://doi.org/10.7281/T1BQ2IHE}. 
\FloatBarrier
\appendix
\counterwithin{table}{section}
\counterwithin{figure}{section}
\renewcommand{\thetable}{\Alph{section}.\arabic{table}}
\renewcommand{\thefigure}{\Alph{section}.\arabic{figure}}
\section{Dataset generation and numerical references}\label{app:data}
The accompanying code provides the initial fields and split indices for the five PDEs in \cref{tab:sampling}.

\begin{table}[!htbp]
\centering\small
\caption[Data splits and discretizations of the PDE problems.]{Data splits and discretizations for the five PDEs. The last three columns give the number of spatial points used to evaluate the PI residual, the number of initial conditions per batch, and the integration step used to train \SLE{}, respectively. Sensors lie on the prediction grid except for 2D Burgers, which uses $32\times32$ sensors. The 1D Burgers grid includes both periodic endpoints. {} For heat, we evaluate the PI residual at 12,288 interior collocation points and compute the test errors at the 9,030 interior nodes of the reference grid. DD grid sizes include padded cells.}\label{tab:sampling}
\begin{tabular}{@{}llcrrr@{}}\toprule
Problem & Fit / validation / test & Prediction mesh & PI points & Batch & $h_{\rm tr}$\\
\midrule
Burgers 1D & 968 / 32 / 500 & $101$ & 8,192 & 64 & 0.02 \\
KS 1D & 968 / 32 / 500 & $128$ & 4,096 & 64 & 0.2 \\
Burgers 2D & 1,000 / 32 / 50 &  $64\times64$ & 16,384 & 32 & 0.01 \\
Navier--Stokes 2D & 768 / 32 / 200 & $128\times128$ & 16,384 & 4 & 0.25 \\
Heat 3D & 768 / 32 / 200 & $32\times32\times16$ & 12,288 & 8 & 0.01 \\
\bottomrule\end{tabular}
\end{table}

\subsection[One-dimensional Burgers' equation]{One-dimensional Burgers' equation}\label{app:burgers1d}

For 1D Burgers~\citep{nayak2026ti,mandl2026piti}, we consider mean-zero periodic Gaussian initial fields with spectral density
\begin{equation}
 S(k)=625^2[5^2+(2\pi k)^2]^{-4},\qquad k\ne 0,\qquad S(0)=0.
 \label{eq:burgersIC}
\end{equation}
The coefficient $625^2$ corresponds to $\sigma=625$ in the generator of the published dataset~\citep{mandl2026piti}, and the pointwise standard deviation of the 1,500 initial fields used here is $0.214$.

We use the first 1,500 realizations of the periodic Burgers dataset of~\citep{mandl2026piti}, whose solutions were computed with the spectral solver of Chebfun on 4,096 points and stored on a $101\times101$ space--time grid over $[0,1]$. Training and checkpoint validation use every second stored snapshot. To extend the solutions to $t=3$, we interpolated each initial field from the 100 distinct periodic nodes to 400 nodes by zero-padding its Fourier coefficients, evaluated the nonlinear term in conservative form with two-thirds dealiasing, and advanced the solution with the fourth-order exponential time-differencing Runge--Kutta method (ETDRK4)~\citep{kassam2005etdrk4} at a time step of $5\times10^{-4}$. The solution was sampled at every fourth node at intervals of 0.02 through $t=3$. On $[0,1]$, the maximum relative $L^2$ discrepancy from the stored test fields is $3.54\times10^{-6}$. Full-horizon validation uses the stored fields through $t=1$ and the same solver thereafter.

\subsection[One-dimensional Kuramoto--Sivashinsky (KS) equation]{One-dimensional Kuramoto--Sivashinsky (KS) equation}

For 1D KS, we consider mean-zero periodic Gaussian initial fields with the prescribed covariance operator~\citep{nayak2026ti}
\begin{equation}
 \mathcal{C}=(-\Delta+4I)^{-1}.
 \label{eq:ksIC}
\end{equation}
The reference solutions were computed with a Fourier pseudospectral discretization on 128 equispaced points over $[0,6\pi)$. The nonlinear term was evaluated in conservative form, with the Nyquist wavenumber set to zero in both the linear and nonlinear terms, and the solution was advanced with ETDRK4 at a time step of $0.1$~\citep{nayak2026ti,kassam2005etdrk4}. We retain every second snapshot, giving 76 snapshots through $t=15$.

\subsection[Two-dimensional Burgers' equation]{Two-dimensional Burgers' equation}\label{app:burgers2d}

For 2D Burgers, we consider periodic Mat\'ern-type Gaussian random initial fields with a correlation length of $0.125$, generated as in~\citep{karumuri2026pilatent} and specified at the 32 points $x_j=j/31$, $j=0,\ldots,31$, along each axis, with a spatial period of $32/31$ in each direction. The pointwise standard deviation of these fields is $0.042$.

The reference solutions were computed with a Fourier pseudospectral discretization on a $128\times128$ grid with two-thirds dealiasing in each direction and advanced with ETDRK4. For DD training, we used a maximum time step of $10^{-3}$ and sampled the solution on the $32\times32$ sensor grid every 0.01 through $t=0.33$; checkpoint validation uses the same grid every 0.05 through $t=0.30$. For full-horizon validation and testing, we halved the maximum time step and evaluated the Fourier interpolant on a uniform $64\times64$ grid over $[0,1]^2$ every 0.05 through $t=2$.

\subsection[Two-dimensional Navier--Stokes equations]{Two-dimensional Navier--Stokes equations}\label{app:ns2d}

For 2D Navier--Stokes~\citep{roy2026anchor}, we consider mean-zero periodic Gaussian initial vorticity fields with covariance operator
\begin{equation}
 \mathcal{C}=7^{3/2}(-\Delta+49I)^{-5/2}.
 \label{eq:nsIC}
\end{equation}

Through $t=15$, the reference solutions were computed on a $256\times256$ Fourier pseudospectral grid with two-thirds dealiasing, with the Crank--Nicolson method for diffusion and the forward Euler method for advection and forcing at a time step of $10^{-4}$, and stored every 0.1. For validation and testing through $t=25$, we continued each solution from $t=15$ on the same grid with second-order exponential time differencing (ETD2) at a time step of $0.01$; halving the step changes the solution by less than $2.4\times10^{-8}$ in the relative $L^2$ norm on the eight test trajectories checked. The inputs, outputs and error norms use $128\times128$ fields obtained from the $256\times256$ solutions, and the test comparison uses snapshots every 0.5.

\subsection[Three-dimensional heat]{Three-dimensional heat}\label{app:heat}

For 3D heat, we consider Gaussian initial temperature profiles in grid-index coordinates $\bm\xi$~\citep{nayak2026ti},
\begin{equation}
 a(\bm\xi)=A\exp[-\|\bm\xi-\bm c\|^2/(2\cdot4^2)],\qquad
 A\sim\mathcal U[0,1],\quad c_j\sim\mathcal U\{4,\ldots,11\}.
\end{equation}

We discretize the L-shaped domain on a uniform $32\times32\times16$ grid by removing the quadrant in which both horizontal indices are greater than or equal to 16. We impose homogeneous Dirichlet boundary conditions on all faces. Unit thermal diffusivity in grid-index coordinates yields the diffusivities in the governing equation~\eqref{eq:heat} when the grid is mapped to the unit cube.

We approximate the spatial derivatives using second-order central differences and advance the solution using the forward Euler method with a time step of $0.01$. We record the solution at intervals of $0.01$ through $t=1$ and $0.05$ thereafter through $t=5$. The whole-trajectory error of \cref{eq:trajectoryerror} gives equal weight to these 181 snapshots, so it weights the interval $[0,1]$ more heavily than the later times.

\subsection[Three-dimensional fracture]{Three-dimensional fracture}\label{app:fracture}

We use the phase-field fracture dataset from Liu et al.~\citep{liuFractureDataset}, which includes 1,100 notched specimens measuring $1\times1\times0.1$. The notch has a length of 0.1, an opening of $10^{-3}$, and a height varying between 0.2 and 0.8. Four cylindrical inclusions of radius 0.02 are distributed along the horizontal line passing through the notch tip. The matrix has $E=210\times10^3$\,MPa, $\nu=0.30$, and $G_c=2.7$\,N/mm, and the inclusions have $2E$, $0.9\nu$, and $1.5G_c$; the phase-field parameters are $\ell=0.02$\,mm and $\kappa=10^{-8}$. These are standard benchmark values rather than calibrated properties of concrete. The lower face is fixed in the loading direction, the upper face is displaced by $0.02\lambda$, and an edge constraint removes rigid-body translations. The reference solutions were computed with FEniCS on tetrahedral meshes refined along the ligament ahead of the notch, with linear elements for the displacement and the damage, 400 load increments, and one staggered iteration per increment.

We use 792 specimens for training, 88 for validation and 220 for testing. We interpolate the training fields onto a uniform $128\times128\times16$ Cartesian grid using the finite-element shape functions and exclude points outside the material domain. For 16 training specimens, interpolation onto the Cartesian grid and back to the finite-element mesh yields mean and maximum whole-trajectory relative $L^2$ errors of $1.495\%$ and $1.805\%$. We validate and test on the original finite-element mesh.

\FloatBarrier
\section{Network and optimization settings}\label{app:training}
\subsection{Hyperparameter search and model selection}\label{app:validation}

We evaluate the validation error after the first update and subsequently every 1,000 updates for the PDEs and every 500 updates for the fracture problem. For the PDEs, we compute the mean relative $L^2$ error over 32 validation trajectories within the training interval. For fracture, we compute the corresponding error over the entire loading path for 88 validation specimens using 4,096 sampled finite-element nodes per specimen.

For both Vanilla and \SLE{}, we consider constant learning rates of $10^{-4}$ and $5\times10^{-4}$, and an initial learning rate of $5\times10^{-4}$ with a decay factor of 0.9 every 5,000 updates. For PI and hybrid training, we additionally consider initial-condition weights of 1, 10, and 100 for each learning-rate schedule. We perform the hyperparameter search using a single seed and select the configuration with the lowest validation error for each architecture and training setting.

For \SLE{}, we investigate the effect of the latent dimension with the round-trip loss disabled across three independent seeds. We select the latent dimension that minimizes the mean validation error over the full prediction horizon, including the extrapolation interval for the PDEs, or over the entire loading path for fracture. For each PDE, we then compare $w_{\rm rt}=0$ and $w_{\rm rt}=0.01$ at the selected dimension using the same criterion. For 3D heat, we apply the amplitude wrapper in both the DD and PI settings for these two comparisons. We train the selected \SLE{} and Vanilla models with two additional seeds.

The learning rate and the initial-condition weight of both models are selected on the training interval, and the checkpoints of all models are selected on the training interval. Since Vanilla has no hyperparameter corresponding to the latent dimension, the selection of $d_z$ on the full horizon applies to \SLE{} only. To examine the effect of this asymmetry, we evaluated the seed-1 candidates of the search over the full horizon (\cref{tab:fullhorizon-selection}). The full-horizon criterion selects a different configuration in five of the ten PDE settings for Vanilla and in six for \SLE{}. When the same criterion is applied to both models, \SLE{} has the lower validation error in every setting. The reported Vanilla and \SLE{} models use the configurations selected on the training interval.

\begin{table}[!htbp]
\centering\footnotesize
\caption{Relative $L^2$ validation error (\%) over the full horizon of the configurations selected on the training interval and on the full horizon, for the seed-1 candidates of the hyperparameter search. The selected quantities are the learning-rate schedule and, for PI and hybrid training, the initial-condition weight. A dash indicates that both criteria select the same configuration. The \SLE{} candidates use $w_{\rm rt}=0$ and the latent dimension of the search stage, which can differ from the selected one; for heat PI, the candidates use $d_z=60$, whereas the reported model uses $d_z=81$ and $w_{\rm rt}=0.01$.}\label{tab:fullhorizon-selection}
\begin{tabular}{@{}llcccc@{}}
\toprule
 & & \multicolumn{2}{c}{Vanilla} & \multicolumn{2}{c}{\SLE{}} \\
\cmidrule(lr){3-4}\cmidrule(l){5-6}
Problem & Setting & Training interval & Full horizon & Training interval & Full horizon \\
\midrule
Burgers 1D & DD & 60.11 & 38.43 & 11.62 & 9.36 \\
 & PI & 19.38 & \textemdash & 9.28 & 5.58 \\
KS 1D & DD & 83.62 & \textemdash & 34.43 & 31.88 \\
 & Hybrid & 79.94 & 76.83 & 24.68 & \textemdash \\
Burgers 2D & DD & 15.20 & \textemdash & 13.92 & 9.96 \\
 & PI & 13.92 & 13.47 & 5.95 & \textemdash \\
Navier--Stokes 2D & DD & 44.48 & 40.27 & 7.19 & 6.98 \\
 & PI & 36.72 & \textemdash & 4.74 & \textemdash \\
Heat 3D & DD & 38.56 & \textemdash & 9.45 & \textemdash \\
 & PI & 55.17 & 31.89 & 41.44 & 20.66 \\
\bottomrule
\end{tabular}
\end{table}

\subsection{Network architectures and training settings}\label{app:network-settings}

\Cref{tab:architecture} summarizes the network architectures and parameter counts for Vanilla and \SLE{}.

\medskip\noindent\begin{minipage}{\linewidth}
\captionsetup{type=table}
\centering\footnotesize
\caption[Network sizes and architectures of the selected models.]{   Trainable parameters and network architectures of Vanilla and \SLE{}. Here $d_z$, $q$, and $R$ denote the latent dimension, number of basis functions, and separation rank, respectively. The lower panel gives the hidden layers and activations for the PDEs.}\label{tab:architecture}
\begin{tabular*}{\linewidth}{@{\extracolsep{\fill}}llrrrrr@{}}\toprule
Problem & Setting & Vanilla parameters & SLED parameters & $d_z$ & $q$ & $R$\\
\midrule
Burgers 1D & DD & 157,556 & \enspace250,164 & \enspace4 & 128 & -- \\
 & PI & 157,556 & 250,164 & 4 & 128 & -- \\
KS 1D & Both & 160,256 & 254,874 & 9 & 128 & -- \\
Burgers 2D & DD & 154,278 & \enspace966,270 & \enspace41 & 128 & 20 \\
 & PI & 154,278 & 976,454 & 60 & 128 & 20 \\
Navier--Stokes 2D & Both &  1,894,246 & \enspace5,135,366 & 60 & 256 & 20 \\
Heat 3D & DD & 249,320 & \enspace2,421,348 & \enspace100 & 100 & 50 \\
 & PI & 249,320 & 2,411,582 & 81 & 100 & 50 \\
Fracture 3D & DD & 131,529 &  2,319,485 &  128 & 100 & 50 \\
\midrule\end{tabular*}\par
{
\begin{tabular*}{\linewidth}{@{\extracolsep{\fill}}lcccc@{}}
Problem & Vanilla branch / \SLE{} encoder & Vanilla trunk / \SLE{} decoder & \SLE{} vector field & Activation \\
\midrule
Burgers 1D, KS & $7\times100$ & $7\times100$ & $4\times100$ & $\tanh$ \\
Burgers 2D & CNN $+\,2\times150$ & $4\times128$ & $4\times128$ & SiLU \\
Navier--Stokes 2D & CNN $+\,2\times150$ & $4\times256$ & $4\times256$ & SiLU \\
Heat 3D & CNN $+\,(256,128)$ & $4\times128$ & $4\times128$ & GELU \\
\bottomrule
\end{tabular*}\par}
\smallskip\begin{minipage}{\linewidth}\footnotesize
Here $m\times n$ denotes $m$ fully connected hidden layers of width $n$, and $(256,128)$ gives successive layer widths. CNN denotes the convolutional layers described below. The \SLE{} decoder comprises the reconstruction branch and spatial trunks. The listed activations apply to the hidden layers, with linear outputs. The \SLE{} spatial trunks in 2D and 3D use $\tanh$ in both the hidden and output layers.
\end{minipage}

\end{minipage}\par\medskip

For both 2D problems, we employ three convolutional layers with 20, 30 and 40 filters of size $3\times3$, respectively, each followed by $2\times2$ average pooling. We employ periodic padding for 2D Navier--Stokes and no padding for 2D Burgers.

For 3D heat, we employ two convolutional layers with 32 filters each, kernel sizes of $3\times3\times3$ and $2\times2\times2$, respectively, and a stride of $(2,2,1)$. We apply max pooling after the first convolution and average pooling after the second.

\begin{table}[!htbp]
\centering\small
\caption{Spatial differentiation in the PI and hybrid losses and coordinate inputs to the trunks. For each model, the trunk inputs are the same across training settings. We train the fracture models on data alone.}\label{tab:features}
\begin{tabularx}{\linewidth}{@{}>{\raggedright\arraybackslash}p{0.14\linewidth}>{\raggedright\arraybackslash}p{0.24\linewidth}Y@{}}
\toprule
Problem & Spatial operator in the physical loss & Coordinate inputs to the trunk \\
\midrule
Burgers 1D & Automatic differentiation, through order two & Raw coordinates; no Fourier embedding. Vanilla takes $(t,x)$; SLED takes $x$. \\
KS 1D & Automatic differentiation, through order four &  No Fourier embedding. Vanilla receives $t$ and $x$ affinely scaled to $[-1,1]$ over their training domains. SLED receives only the scaled spatial coordinate. \\
Burgers 2D & Automatic differentiation, through order two & Each axis uses its raw coordinate and ten sine/cosine pairs, at frequencies $\pi k$, $k=1,\ldots,10$. SLED has 21 inputs per axis factor; Vanilla has 42 spatial inputs plus raw time. \\
Navier--Stokes 2D & FFT spatial gradients and Laplacian; Fourier Poisson inversion for velocity & Sixteen sine/cosine pairs per axis at frequencies $2\pi k$, $k=1,\ldots,16$, without raw spatial coordinates. SLED has 32 inputs per axis factor; Vanilla combines the 64 spatial features with the two forcing features of \cref{eq:clock}. \\
Heat 3D & Automatic differentiation, through order two & Raw coordinates; no Fourier embedding. SLED uses three univariate factors; Vanilla takes $(t,x,y,z)$. \\
Fracture 3D & None: supervised field and increment losses & Five dyadic sine/cosine pairs at $\pi2^k$, $k=0,\ldots,4$, plus each raw scalar. SLED factors $x$, $(y,y-h_{\rm n})$, and $z$ into 11, 22, and 11 inputs; Vanilla receives all 44 spatial features plus load. \\
\bottomrule
\end{tabularx}
\par\smallskip\footnotesize\raggedright

Only coordinate inputs use Fourier features. In the Navier--Stokes PI loss, both models use automatic differentiation in time and propagate parameter gradients through the Fourier transforms.
\end{table}

We employ the Adam optimizer in single precision for all experiments. \Cref{tab:optimization} lists the settings for the five PDEs.

\begin{table}[!htbp]
\centering\footnotesize
\caption{Adam settings for the five-seed comparisons. Budgets are in thousands of updates. Decay multiplies the learning rate by $0.9$ every 5,000 updates. A zero in the last column indicates no gradient clipping.}\label{tab:optimization}
\begin{tabular*}{.74\linewidth}{@{\extracolsep{\fill}}lllrlr@{}}\toprule
Problem & Setting & Model & Budget & Initial LR / schedule & Clip \\
\midrule
Burgers 1D & DD / PI & Both & 200 & $5\times10^{-4}$ decay & 0 \\
Kuramoto--Sivashinsky 1D & DD / hybrid & Both & 200 & $5\times10^{-4}$ decay & 0 \\
Burgers 2D & DD / PI & Both & 200 & $5\times10^{-4}$ decay & 1 \\
Navier--Stokes 2D & DD & SLED & 200 & $5\times10^{-4}$ decay & 1 \\
 & DD & Vanilla & 200 & $5\times10^{-4}$ constant & 1 \\
 & PI & SLED & 200 & $10^{-4}$ constant & 1 \\
 & PI & Vanilla & 200 & $5\times10^{-4}$ decay & 1 \\
Heat 3D & DD / PI & Both & 300 & $5\times10^{-4}$ decay & 1 \\
\bottomrule
\end{tabular*}
\par\smallskip\begin{minipage}{.74\linewidth}\footnotesize

Clip denotes the threshold for the global gradient norm. We use neither dropout nor batch normalization.
\end{minipage}
\end{table}

\begin{table}[!htbp]
\centering\footnotesize
\caption[Loss weights for the five PDEs.]{ Loss weights in \cref{eq:loss} for the five PDEs. The first five weights apply to PI or hybrid training. For DD training, $w_d=1$ and $w_r=w_b=w_0=0$. The last two columns give the round-trip weights for \SLE{}. For Vanilla, $w_{\rm rt}=0$ throughout.}\label{tab:losses}

{
\begin{tabular*}{.92\linewidth}{@{\extracolsep{\fill}}lccccccc@{}}
\toprule
& \multicolumn{5}{c}{PI / hybrid} & \multicolumn{2}{c}{\SLE{} round-trip weight $w_{\rm rt}$} \\
\cmidrule(lr){2-6}\cmidrule(l){7-8}
Problem & $w_d$ & $w_r$ & $w_b$ & $w_0$ (Vanilla) & $w_0$ (\SLE{}) & DD & PI / hybrid \\
\midrule
Burgers 1D       & 0 &   1 & 1 &  10 & 10 & 0.01 & 0    \\
KS 1D            & 1 &   1 & 1 &   1 &  1 & 0.01 & 0    \\
Burgers 2D       & 0 &   1 & 1 &  10 & 10 & 0    & 0    \\
Navier--Stokes 2D & 0 & 100 & 0 &   1 &  1 & 0.01 & 0    \\
Heat 3D          & 0 &   1 & 1 & 100 &  1 & 0    & 0.01 \\
\bottomrule
\end{tabular*}\par}

\par\smallskip\begin{minipage}{.92\linewidth}\footnotesize
For Navier--Stokes, we divide the data and initial-condition mean squared errors by the corresponding mean squared reference value plus $10^{-6}$.
\end{minipage}
\end{table}

At each training update, we sample initial conditions and 15 time instances with replacement and include the final training time as the sixteenth instance. For hybrid KS training, we additionally evaluate the data-driven loss at eight time instances on a batch drawn from the 200 labeled trajectories.

For 2D Burgers, we impose the initial condition at 4,096 points and periodic boundary conditions at 64 pairs of points along each coordinate direction. For heat, we impose the initial condition at 2,048 points and the Dirichlet boundary conditions at 128 points per face.

\FloatBarrier
\subsection{Additional one-dimensional baselines}\label{app:one-dimensional-baselines}

We adopt the network architectures and model-specific hyperparameters of TI-DeepONet, PITI-DeepONet, and Latent NO from their respective publications and implementations~\citep{nayak2026ti,mandl2026piti,karumuri2026pilatent}, without additional hyperparameter search. Their learning rate is fixed at $10^{-4}$, whereas the learning rates of Vanilla and \SLE{} were selected by the search in \ref{app:validation}. The 1D Burgers and KS results of PITI-DeepONet in~\citep{mandl2026piti} were obtained with a hybrid loss that includes labeled solution fields. Here, PITI-DeepONet is trained with the PI loss alone for 1D Burgers and with the hybrid loss of the other KS models, which includes 200 labeled trajectories. For 1D Burgers at $t=1$, the mean relative $L^2$ error on the 500 test trajectories is $15.60\%$ for PITI-DeepONet (three seeds) and $5.41\%$ for \SLE{} (five seeds), whereas~\citep{mandl2026piti} reports $1.8\%$ for the hybrid PITI-DeepONet.

Latent NO maps the initial field and query time to a nine-dimensional latent state and reconstructs the field using a second DeepONet. For each baseline, we consider three independent seeds and apply the same checkpoint selection criterion over the first 200,000 Adam updates at a constant learning rate of $10^{-4}$.

For TI-DeepONet, we employ RK4 with time steps of $0.02$ and $0.2$ for 1D Burgers and KS, respectively. For PITI-DeepONet, we employ RK4 for 1D Burgers and the forward Euler method for KS, both with a time step of $0.01$.

\subsection{Fracture models and training settings}\label{app:fracture-training}

We sort the inclusions by horizontal position and normalize the geometric parameters. We scale the spatial coordinates to $[-1,1]$ and retain the original units for the vertical offset from the notch height (Table~\ref{tab:features}). All networks have four hidden layers of width 128. The \SLE{} spatial trunks employ hyperbolic tangent activation functions in both the hidden and output layers. The remaining networks employ SiLU activation functions in the hidden layers and linear output layers.

We integrate the latent dynamics over the normalized loading path using 100 RK4 steps.
\[
  \frac{\mathrm{d}z}{\mathrm{d}\lambda}
  =\bm a\odot\bigl[\tanh F_\phi(z,\lambda,\bm\mu)-z\bigr],
  \qquad z(0)=\tanh E_\eta(\bm\mu),
  \qquad \bm a=4\sigma(\bm\rho)\quad\text{with trainable }\bm\rho.
\]

At each training update, we select four specimens and sample a $32\times32\times16$ spatial subgrid without replacement along each coordinate direction. We additionally select 21 nonoverlapping pairs of consecutive load levels, including the initial and final loads. We weight the squared errors in the damage field and its increments by the following factors, respectively,
\[
  1+4d \qquad\text{and}\qquad 10\bigl[1+4\max(d_{\rm left},d_{\rm right})\bigr].
\]
We approximate the spatial integral in the loss function using trapezoidal quadrature. We train both models for 200,000 Adam updates at a constant learning rate of $5\times10^{-4}$, with a global gradient clipping threshold of one.

\FloatBarrier
\section{Protocols of the cost measurements}\label{app:scaling}\label{app:cost}
\subsection{Spatial scaling of training updates}

For each grid size, we perform three independent timing experiments with identical network initialization and training batches. After ten warm-up updates, we measure the execution time of at least 30 synchronized training updates over at least five seconds. Each update includes evaluating the loss function, computing gradients, and updating parameters using Adam. We exclude compilation, data preparation, and transfer times and report the median of the three median update times.

We disable GPU memory preallocation and limit the memory available to JAX to 90\% of the device memory. Each repeat at each grid size runs in a separate process, which reads the peak number of bytes allocated on the device (\texttt{peak\_bytes\_in\_use} returned by \texttt{memory\_stats()}) after the last timed update. This peak includes the warm-up updates of that repeat and excludes the CUDA context and memory that the allocator reserves but does not allocate. We report the maximum over the three repeats. For 1D Burgers and KS, the DD ratios on the largest grid agree to the reported precision because the two problems use nearly identical networks, batch sizes, and numbers of loss times, and the reconstruction on $10^6$ points dominates both time and memory.

For both Vanilla and \SLE{}, we vary the number of spatial queries while keeping the batch sizes (Table~\ref{tab:sampling}) and sampled time instances fixed. For \SLE{}, we integrate the latent state over the entire training interval. For DD training, we interpolate the available solution fields onto the prescribed spatial grids, accounting for periodicity where applicable. For fracture, we interpolate the damage fields from the finite-element mesh onto the Cartesian grids. We retain the data-driven loss for hybrid KS training and, when applicable, evaluate the round-trip loss on the original sensor grid.

\subsection{Integrator accuracy}

We evaluate RK4, AB2, and AB2--AM2 using the same model checkpoints and test trajectories at the following integration step sizes,
\[
  h\in\{0.001,\,0.005,\,0.01,\,0.05,\,0.1,\,0.5,\,1\}.
\]
We additionally consider the integration step used during training for each PDE.

\subsection{GPU inference timings}\label{app:inference-timing}

We measure the inference time for a single input and the entire test set separately. For each experiment, we perform four warm-up evaluations followed by 25 synchronized evaluations and report the median execution time. For single-input inference, we evaluate five different test inputs individually, five times each. Each evaluation returns the complete solution trajectory. We exclude compilation, data transfers, and file operations from the measurements.

We perform all computations in single precision, with the inputs and network parameters residing on the GPU. We evaluate the Vanilla trunk in blocks of four time instances. For heat, we evaluate both models on the complete rectangular grid containing the L-shaped domain and employ the amplitude wrapper in both settings.

We measure the execution time of the numerical solvers under the same conditions. We employ dealiased Fourier discretizations for the periodic problems and second-order finite differences for heat. We use classical RK4 with a dense-output technique to obtain the numerical solution at the same output times as the neural operators, while retaining the solver's internal integration steps. For KS, we additionally employ integrating-factor RK4 with integration steps aligned with the output times.

We assess temporal convergence by halving the integration step for five initial conditions per PDE. For heat, we also compare solutions obtained with dense output with those obtained using RK4 at a time step of $0.005$. Across the 200 test trajectories, the maximum relative $L^2$ difference at the interpolated output times is $0.056\%$.

\subsection{Full spatial-query sweeps}\label{app:scaling-curves}

Dotted lines indicate the spatial grids used during training. Shaded regions represent the range of median update times and peak allocated memory across the three independent experiments. Crosses indicate GPU memory exhaustion.

\begin{figure}[!htbp]\centering
\includegraphics[width=.98\linewidth]{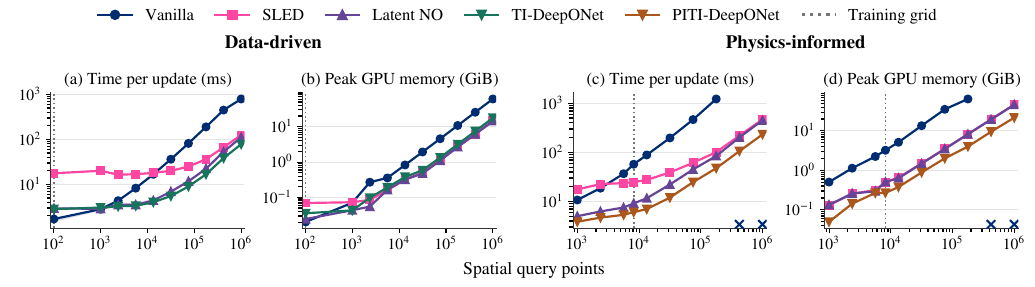}
\caption{Time per training update and peak GPU memory for 1D Burgers with (a,b) DD and (c,d) PI training, including the additional 1D baselines.}
\label{fig:scaling-burgers1d}
\end{figure}

For 1D Burgers, an update of \SLE{} takes longer than an update of TI-DeepONet, PITI-DeepONet, and Latent NO on nearly all grids (\cref{fig:scaling-burgers1d}). In one dimension, the trunk of \SLE{} is a single network, so the factorization does not reduce the trunk evaluations, and the encoder and the latent integration add a fixed cost.

\begin{figure}[!htbp]\centering
\includegraphics[width=.98\linewidth]{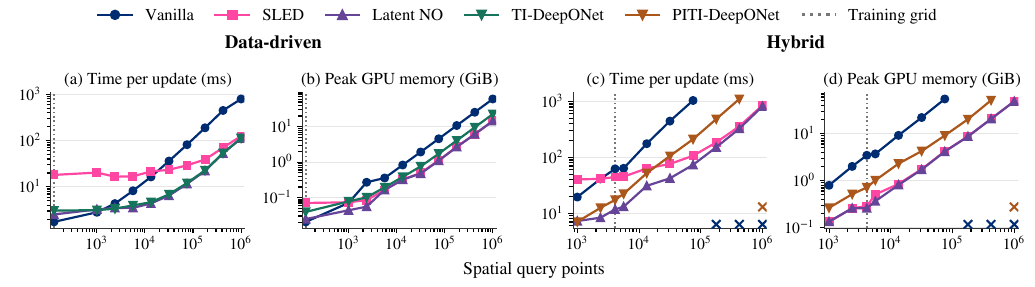}
\caption{Time per training update and peak GPU memory for KS with (a,b) DD and (c,d) hybrid training, including the additional 1D baselines.}
\label{fig:scaling-ks1d}
\end{figure}

\begin{figure}[!htbp]\centering
\includegraphics[width=.98\linewidth]{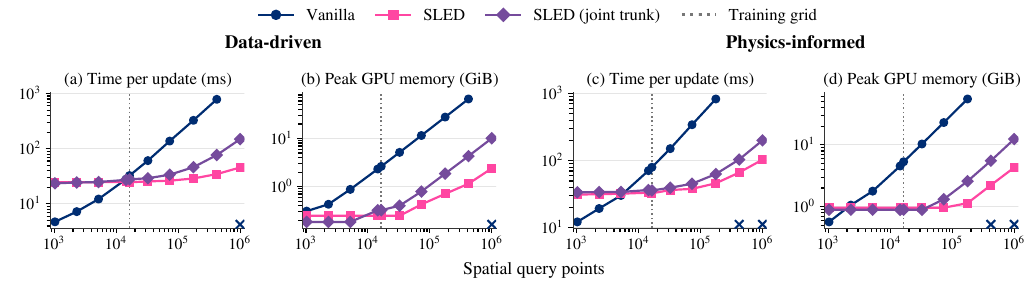}
\caption{Time per training update and peak GPU memory for 2D Navier--Stokes with (a,b) DD and (c,d) PI training.}
\label{fig:scaling-ns2d}
\end{figure}

\begin{figure}[!htbp]\centering
\includegraphics[width=.98\linewidth]{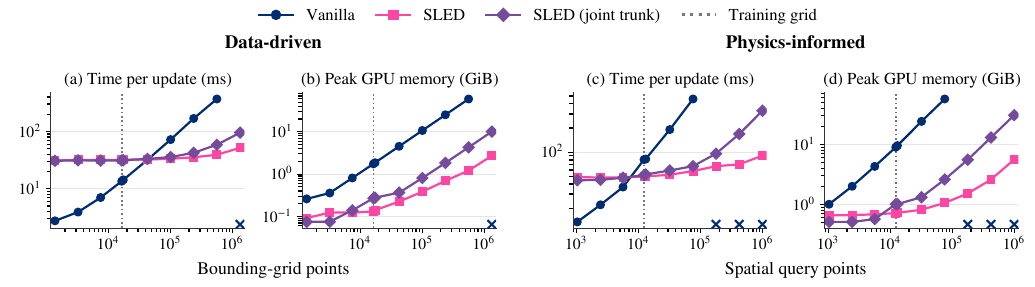}
\caption{Time per training update and peak GPU memory for 3D heat with (a,b) DD and (c,d) PI training. The DD grid includes padded cells, and the PI grid includes only points inside the domain.}
\label{fig:scaling-heat3d}
\end{figure}

\begin{figure}[!htbp]\centering
\includegraphics[width=.60\linewidth]{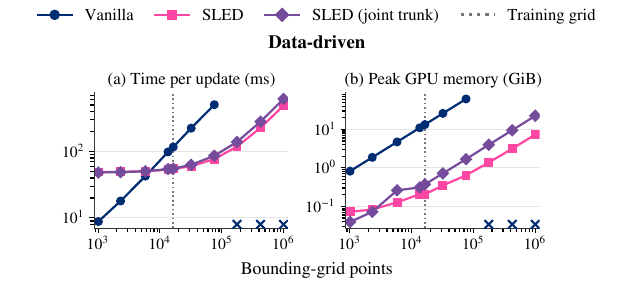}
\caption{(a) Time per training update and (b) peak GPU memory for fracture as the number of Cartesian grid points per specimen increases.}
\label{fig:scaling-fracture}
\end{figure}
\FloatBarrier

\section{Supplementary field plots}\label{app:field-plots}

\begin{figure}[!htbp]\centering
\includegraphics[width=\linewidth]{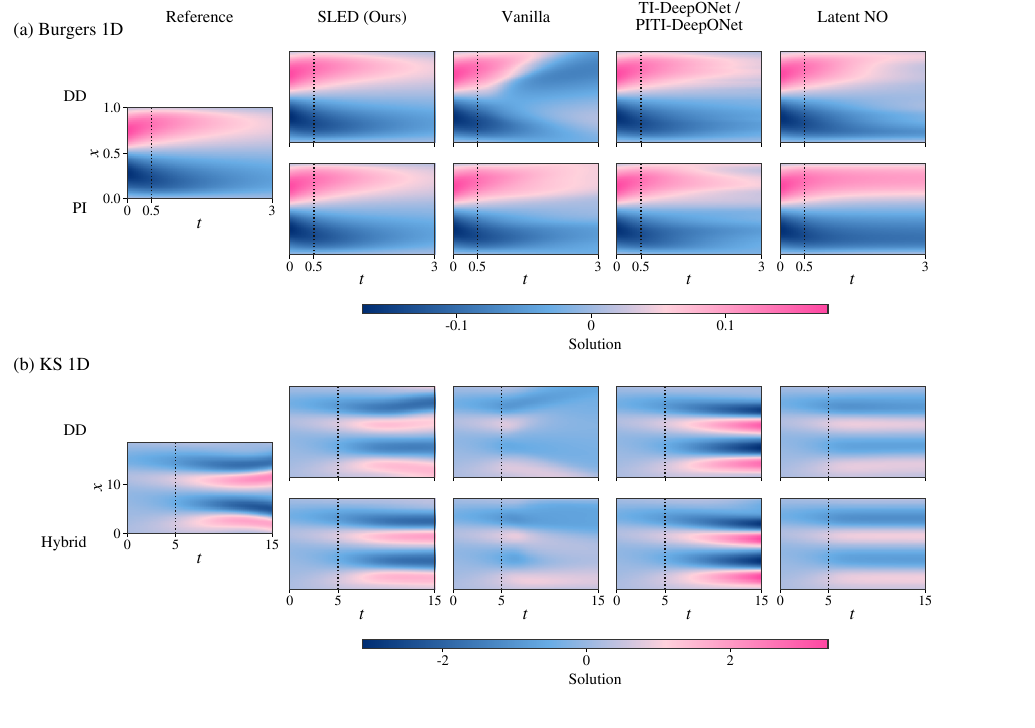}
\caption{Reference and predicted solutions for the 1D Burgers and KS test trajectories in \cref{fig:burgers1d}. The fields share a color scale within each problem. The fourth column shows TI-DeepONet for DD and PITI-DeepONet for PI or hybrid training. Dotted lines mark the end of the training interval.}
\label{fig:predictions-1d}
\end{figure}

\FloatBarrier

\section{Heat amplitude wrapper}\label{app:test-distributions}

For 3D heat, without the amplitude wrapper, DD \SLE{} yields comparable mean absolute $L^2$ errors at the endpoint for the lowest and highest initial-amplitude quartiles (1.50 and 1.85, respectively). However, the corresponding mean relative errors are $251.38\%$ and $23.89\%$, respectively. The amplitude wrapper reduces the mean relative endpoint error for the lowest quartile to $22.96\%$. These 50 test fields account for $92.4\%$ of the overall error reduction.

\begin{table}[!htbp]
\centering\small
\caption{Effect of the amplitude wrapper (\cref{eq:amplitude}) on prediction errors for 3D heat. We evaluate each trained model with and without the wrapper and average the relative $L^2$ errors (\%) over 200 test trajectories and five seeds. Bold indicates the lower error for each model and metric.}\label{tab:heat-amplitude}
\begin{tabular}{@{}lllccc@{}}
\toprule
Regime & Model & Inference
 & In-domain & Endpoint & Full horizon \\
 & & & $t\in[0,0.33]$ & $t=5$ & $t\in[0,5]$ \\
\midrule
DD & Vanilla & Raw & 1.17 & \textbf{179.85} & \textbf{47.53} \\
 & Vanilla & Wrapped & \textbf{1.09} & 179.87 & 47.55 \\
 & SLED & Raw & 1.13 & 84.61 & 18.60 \\
 & SLED & Wrapped & \textbf{0.63} & \textbf{22.83} & \textbf{6.83} \\
\addlinespace
PI & Vanilla & Raw & 2.42 & 130.95 & 44.42 \\
 & Vanilla & Wrapped & \textbf{2.40} & \textbf{130.56} & \textbf{44.35} \\
 & SLED & Raw & 2.93 & 23.27 & 8.89 \\
 & SLED & Wrapped & \textbf{2.35} & \textbf{22.29} & \textbf{8.47} \\
\bottomrule
\end{tabular}
\end{table}
\FloatBarrier

\FloatBarrier
\section{Supplementary ablation results}\label{app:ablation-results}

\begin{table}[!htbp]
\centering\footnotesize
\caption{  Mean relative $L^2$ errors (\%) for different latent dimensions of \SLE{}. We use three seeds and omit the round-trip penalty. In each row, the errors follow the order of the listed values of $d_z$. Bold indicates the lowest mean before rounding for each metric. Both heat models use the amplitude wrapper. For fracture, we report only the error over the entire loading path.}\label{tab:ablation-dim}

\setlength{\tabcolsep}{3pt}
\resizebox{\linewidth}{!}{\begin{tabular}{@{}lllccc@{}}
\toprule
Problem & $d_z$ & Regime & In-domain & Endpoint & Full horizon \\
\midrule
Burgers 1D & 4/9/18/32 & DD & 3.63\,/\,\textbf{1.07}\,/\,2.55\,/\,1.33 & \textbf{23.24}\,/\,53.33\,/\,75.04\,/\,175.79 & \textbf{8.78}\,/\,12.55\,/\,17.94\,/\,37.24 \\
 &  & PI & 4.23\,/\,1.74\,/\,1.64\,/\,\textbf{1.24} & \textbf{12.94}\,/\,23.34\,/\,24.86\,/\,93.06 & 6.21\,/\,\textbf{6.04}\,/\,6.58\,/\,16.57 \\
\addlinespace[2pt]
KS 1D & 4/9/18/32 & DD & 24.35\,/\,\textbf{2.46}\,/\,4.26\,/\,2.57 & 73.55\,/\,\textbf{44.65}\,/\,72.74\,/\,80.48 & 50.74\,/\,\textbf{24.38}\,/\,45.59\,/\,49.47 \\
 &  & Hybrid & 28.70\,/\,\textbf{2.33}\,/\,5.26\,/\,5.21 & 77.21\,/\,\textbf{34.03}\,/\,60.65\,/\,74.08 & 56.23\,/\,\textbf{17.89}\,/\,35.89\,/\,45.11 \\
\addlinespace[2pt]
Burgers 2D & 32/41/60/81/100 & DD & 17.13\,/\,10.63\,/\,8.29\,/\,8.12\,/\,\textbf{8.09} & \textbf{8.60}\,/\,18.22\,/\,56.45\,/\,56.13\,/\,158.00 & 12.72\,/\,\textbf{10.44}\,/\,15.35\,/\,14.87\,/\,33.44 \\
 &  & PI & 17.06\,/\,10.19\,/\,8.12\,/\,\textbf{8.09}\,/\,8.13 & 5.26\,/\,\textbf{3.64}\,/\,10.75\,/\,14.80\,/\,14.63 & 12.23\,/\,7.28\,/\,\textbf{6.46}\,/\,7.02\,/\,6.99 \\
\addlinespace[2pt]
Navier--Stokes 2D & 32/60/81/100 & DD & 4.91\,/\,3.60\,/\,3.33\,/\,\textbf{3.29} & 58.34\,/\,\textbf{47.42}\,/\,47.76\,/\,58.62 & 9.69\,/\,\textbf{7.23}\,/\,7.32\,/\,8.45 \\
 &  & PI & 5.28\,/\,3.96\,/\,3.74\,/\,\textbf{3.62} & 23.71\,/\,\textbf{22.54}\,/\,32.16\,/\,39.60 & 6.31\,/\,\textbf{5.41}\,/\,6.01\,/\,6.62 \\
\addlinespace[2pt]
Heat 3D & 18/32/60/81/100 & DD & 0.64\,/\,0.64\,/\,\textbf{0.61}\,/\,0.62\,/\,0.63 & 28.67\,/\,23.20\,/\,24.04\,/\,24.77\,/\,\textbf{22.03} & 8.03\,/\,\textbf{6.74}\,/\,7.12\,/\,7.35\,/\,6.78 \\
 &  & PI & \textbf{2.23}\,/\,2.40\,/\,2.25\,/\,2.28\,/\,2.29 & 27.91\,/\,\textbf{24.17}\,/\,32.53\,/\,25.80\,/\,26.57 & 9.01\,/\,8.92\,/\,10.03\,/\,\textbf{8.33}\,/\,8.73 \\
\addlinespace[2pt]
Fracture 3D & 32/60/81/100/128 & DD & \textemdash & \textemdash & 13.01\,/\,13.07\,/\,\textbf{12.73}\,/\,12.88\,/\,12.87 \\
\bottomrule
\end{tabular}}
\end{table}

\begin{table}[!htbp]
\centering\small
\caption{Mean relative $L^2$ errors (\%) over the test trajectories and three seeds for 2D Burgers and 3D heat in the DD setting. Matched Vanilla denotes the wider Vanilla network with approximately the same number of trainable parameters as \SLE{}. Bold indicates the lowest error for each problem and metric.}\label{tab:ablation-params}

\begin{tabular}{@{}llrrrr@{}}
\toprule
Problem & Model & Parameters & In-domain & Endpoint & Full horizon \\
\midrule
Burgers 2D & Vanilla & 154,278 & 7.96 & 50.36 & 15.48 \\
 & Matched Vanilla & 966,282 & \textbf{7.78} & 54.31 & 17.42 \\
 & SLED & 966,270 & 10.63 & \textbf{18.22} & \textbf{10.44} \\
\addlinespace
Heat 3D (wrapped) & Vanilla & 249,320 & 1.11 & 192.51 & 50.54 \\
 & Matched Vanilla & 2,386,395 & 0.71 & 293.35 & 78.36 \\
 & SLED ($d_z=32$) & 2,386,396 & \textbf{0.64} & \textbf{23.20} & \textbf{6.74} \\
\bottomrule
\end{tabular}
\end{table}

Based on the measured median execution times per update, training the parameter-matched PI Vanilla models would require approximately 37.2 GPU hours for 2D Burgers (200,000 updates at 0.670\,s per update) and 94.3 GPU hours for 3D heat (300,000 updates at 1.132\,s per update), excluding initialization, validation, and checkpointing. Given the computational expense and the results of the DD ablation in Section~\ref{sec:ablation-params}, we restrict the parameter-matched PI experiments to computational cost measurements.
\FloatBarrier


\FloatBarrier

\end{document}